\documentclass[lettersize,journal]{IEEEtran}
\usepackage{amsmath,amsfonts}
\usepackage{algorithmic}
\usepackage{algorithm}
\usepackage{array}
\usepackage[caption=false,font=normalsize,labelfont=sf,textfont=sf]{subfig}
\usepackage{textcomp}
\usepackage{stfloats}
\usepackage{url}
\usepackage{verbatim}
\usepackage{graphicx}
\usepackage{cite}
\usepackage{newtxtext} 
\usepackage{newtxmath} 
\usepackage{multirow}
\usepackage{booktabs} 
\usepackage[table]{xcolor} 
\usepackage{hyperref}
\hypersetup{
  colorlinks=true,
  pdftitle={PTFuse: Prompt-Guided Third-Party Modality Exploration for Infrared-Visible Image Fusion},
  pdfauthor={Jianpu Liu, Yang Yang, Yue Lang, Di Miao, Mo Chen}
}

\definecolor{bestcolor}{HTML}{FF9999}    
\definecolor{secondcolor}{HTML}{99CCFF} 
\newcommand{\module}[1]{\mathit{#1}}
\begin{document}

\title{PTFuse: Prompt-Guided Third-Party Modality Exploration for Infrared-Visible Image Fusion}

\author{Jianpu~Liu,
Yang~Yang*,~\IEEEmembership{Senior Member,~IEEE},
Yue~Lang,~\IEEEmembership{Member,~IEEE},
Di~Miao,
and Mo~Chen
        \thanks{This work was supported in part by the National Natural Science Foundation of China under Grant 62471329, and Grant 62401195. \emph{(Corresponding author: Yang Yang.)}}
        \thanks{Jianpu Liu, and Yang Yang* are with the School of Electrical and Information Engineering, Tianjin University, Tianjin 300072, China (e-mail: yang\_yang@tju.edu.cn).}
        \thanks{Yue Lang is with the School of Electric and Information Engineering, Hebei University of Technology, Tianjin 300401, China.}
        \thanks{Di Miao is with the School of Electronic Engineering, Tianjin University of Technology and Education, Tianjin 300222, China.}
        \thanks{Mo Chen is with the School of Computer Science, Beijing Information Science and Technology University, Beijing 100192, China.}
        \thanks{Author accepted manuscript. Published as J. Liu, Y. Yang, Y. Lang, D. Miao, and M. Chen, \textquotedblleft PTFuse: Prompt-Guided Third-Party Modality Exploration for Infrared--Visible Image Fusion,\textquotedblright\ \emph{IEEE Internet of Things Journal}, vol.~13, no.~17, pp.~40945--40961, Sept.~2026. DOI: \href{https://doi.org/10.1109/JIOT.2026.3711070}{10.1109/JIOT.2026.3711070}.}
        \thanks{\textcopyright~2026 IEEE. Personal use of this material is permitted. Permission from IEEE must be obtained for all other uses, in any current or future media, including reprinting/republishing this material for advertising or promotional purposes, creating new collective works, for resale or redistribution to servers or lists, or reuse of any copyrighted component of this work in other works.}}

\maketitle

\begin{abstract}
Within the collaborative sensing frameworks of the Internet of Things (IoT), the integration of multi-modal data is essential for reliable environmental perception. Current paradigms generally operate under the implicit premise that the fused image comprises an integrated synthesis of source qualities, neglecting the fact that the fused image possesses its own distinct properties in modality, diverging from the source images. We have introduced a novel framework for fusing visible and infrared images, called \textit{PTFuse}, which promotes the fused image with the special `third-party' modality. The \textit{PTFuse} incorporates two key components: the \textit{Text-Guided Modality-aware Adversarial Learning (TeMAL)}, responsible for shifting the fusion paradigm from content awareness to modality awareness, and the \textit{Patch-Aware Triplet Supervision (PATS)}, which prevents the fused image from occurring the wrong `third-party' pattern in local areas. Extensive experiments on three public benchmarks, including two cross-dataset evaluations, demonstrate that \textit{PTFuse} outperforms state-of-the-art methods in both visual quality and quantitative metrics, while providing significant benefits for downstream detection and segmentation tasks. The visualization results indicate that the fused images consistently exhibit a third-party modality differing from the original ones, demonstrating that the focus on the unique modality improves the fused image quality. The code is available at \url{https://github.com/liujianpu/PTFuse}.
\end{abstract}


\section{INTRODUCTION}
\label{INTRODUCTION}
\IEEEPARstart{T}{he} integration of infrared and visible sensors enhances scene understanding in complex environments~\cite{yang2025scfusion, zhang2023visible, zhang2021deep, karim2023current,ding2025dskfuse} through image fusion technology, which delivers a comprehensive representation by combining thermal data with detailed textures from both infrared and visible images~\cite{zhang2024comprehensive, liu2024infrared, yang2025collaborative}. To achieve this objective, researchers have devised multiple methodologies, including multi-scale transforms and deep learning techniques utilizing auto-encoders, CNNs, and Transformers~\cite{zhang2024comprehensive, ma2021stdfusionnet, cheng2025one}. Furthermore, generative models, including GANs and Diffusion models, have been utilized to capture the probability distributions of both visible and infrared modalities~\cite{ma2020ganmcc, rao2023tgfuse, zhao2023ddfm, tang2025mask, yang2025collaborative}.

\begin{figure}[!t]
  \centering
  \includegraphics[width=\columnwidth]{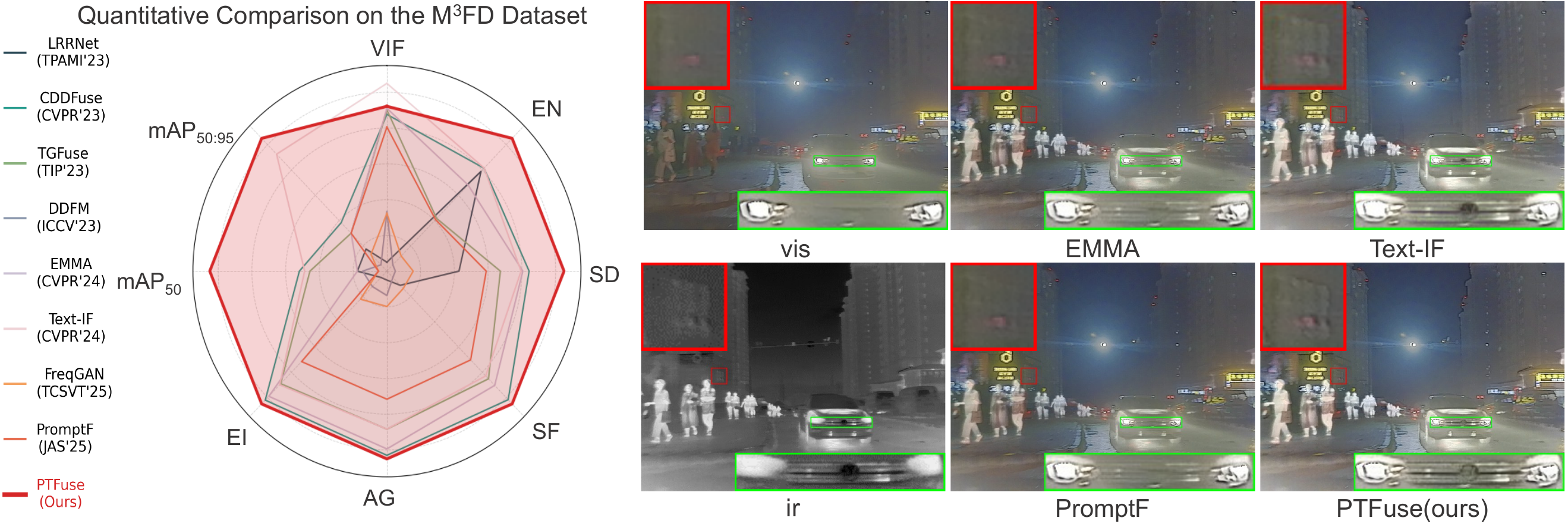}
  \vspace{-0.1in}
  \caption{Left: Quantitative comparison on the M$^3$FD dataset validates the superiority of \textit{PTFuse}. Right: The car bumper's texture and thermal information are both successfully preserved in the results generated by PTFuse, in contrast to other methods that either fail or insufficiently preserve both types of information. This clearly illustrates the existence of the ``third-party" modality in the car bumper regions (shown by the green box).}
  \label{fig:Problem}
\end{figure}

Many current paradigms for infrared-visible image fusion operate under the assumption that the resulting fused image should be a harmonious synthesis of the source images, with the goal of maintaining the content and characteristics of both modalities. In the context of the unsupervised nature of the fusion task, existing methods nearly ensures that the fusion images align with both source qualities in distribution, whereas complicates optimization and makes the fusion model susceptible to producing unclear outputs, particularly in areas where the source images exhibit considerable differences. 

This misperception stems from the fact that the fused image is not simply a merger of the two sources, rather, it transforms into a new modality with unique characteristics, referring as to the \textit{`third-party' modality}. Contemporary methodologies often overlook the \textit{Intrinsic Modal Incompatibility}, which denotes the fusion model's tendency to mediate between the two parent modalities instead of creating a distinct identity for the `third-party' modality. This issue causes conflict in content information from the places with substantial disparities between the visible or infrared modalities, resulting in characteristics that do not fully correspond to either the source modalities (see Fig.~\ref{fig:Problem}). 

Based on this consideration, this paper focuses on encouraging the exhibition of `third-party' modality characteristics in the fused image. \textit{The `third-party' modality denotes characteristics that cannot be exclusively perceived in either source image, but instead arise from the fusion process as a unique representation.} For example, in the case of a car bumper, the visible image may capture detailed textures but fail to reveal thermal information, while the infrared image may provide thermal cues but lack fine details. The fused image, as a `third-party' modality, should ideally integrate these aspects to present a comprehensive representation that is not strictly aligned with either source.

The main contributions of this work are summarized as follows:
\begin{itemize}
  \item We propose \textit{PTFuse}, a visible-infrared image fusion framework that emphasizes the specification in fused modality, differing from the source modalities. This concern challenges the notions inside the conventional harmonious synthesis assumption, emphasizing the \textit{Intrinsic Modal Incompatibility} as the fundamental barrier to high-quality fusion.
  \item We propose \textit{Text-Guided Modality-aware Adversarial Learning (TeMAL)} to enhance the model's modality awareness fundamentally. By utilizing text prompts as the catalyst for `third-party' modality, the model shifts the optimization focus from passive content preservation to active modality construction, enabling the model to attend to identifying the distinct `third-party' modality in fused images.
  \item We introduce \textit{Patch-Aware Triplet Supervision (PATS)} to prevent the fused results from falling into wrong `third-party' patterns. We have design to identify the regions susceptible to modal incompatibility from a patch perspective, and propose a triplet-based self-supervision mechanism to achieve this purpose.
  \item Extensive evaluations on three public benchmarks demonstrate that \textit{PTFuse} achieves state-of-the-art performance in the visible-infrared image fusion task. Moreover, it produces substantial enhancements in subsequent detection and segmentation applications, and the visualization outcomes reveal notable `third-party' characteristics, which are demonstrated to enhance the quality of the fused images.
\end{itemize}

\section{RELATED WORKS}

\subsection{Deep Learning-Based Fusion Methods}
Deep learning has established itself as the dominant paradigm in image fusion. Deterministic approaches, ranging from CNN-based~\cite{xu2020u2fusion, li2023lrrnet} to Transformer-based~\cite{wang2022swinfuse} and hybrid architectures~\cite{zhao2023cddfuse}, have significantly advanced feature extraction and integration capabilities. However, these methods typically operate on an implicit assumption of harmonious synthesis, treating fusion as a feature combination task without explicitly defining the distinct identity of the target modality. On the other hand, generative approaches such as GANs~\cite{ma2019fusiongan, ma2020ganmcc} and Diffusions~\cite{zhao2023ddfm, tang2025mask,wang2025diffusion} introduce adversarial learning to align global distributions. Nevertheless, such probability-driven optimization often suffers from an under-constrained solution space. Without precise local regulation, these methods are prone to optimization instability, failing to guarantee consistent structural fidelity in the fused results.

\subsection{Language-Driven Fusion Methods}
Language provides rich semantic information and serves as a direct medium for human-machine interaction. Recent advances in Vision-Language Models (VLMs) have inspired a new wave of text-prompt-based methods in infrared-visible image fusion, demonstrating that high-level semantic abstractions can effectively guide low-level vision tasks.

Pioneering works such as Text-IF~\cite{yi2024text} and FILM~\cite{zhao2024image} introduced textual descriptions to mitigate fusion degradation, utilizing pre-trained models like SAM~\cite{Kirillov_2023_ICCV} and GPT~\cite{OpenAI_GPT4_2023} to enhance semantic consistency. Subsequent methods like TextFusion~\cite{cheng2025textfusion} and LarTap~\cite{wang2025lartap} further refined this integration by injecting fine-grained text features into the generation process. More recently, PromptF~\cite{liu2024promptfusion} and OmniFuse~\cite{zhang2025omnifuse} leveraged contrastive learning and region-specific masks to align visual features with semantic spaces. Collectively, these studies have successfully validated the feasibility of leveraging textual semantics to address low-level visual challenges. Inspired by this paradigm, we further explore the potential of language, extending its role to the definition of modality identity to resolve the intrinsic ambiguity in unsupervised fusion.

\begin{figure*}[htbp]
  \centering
  \includegraphics[width=\textwidth]{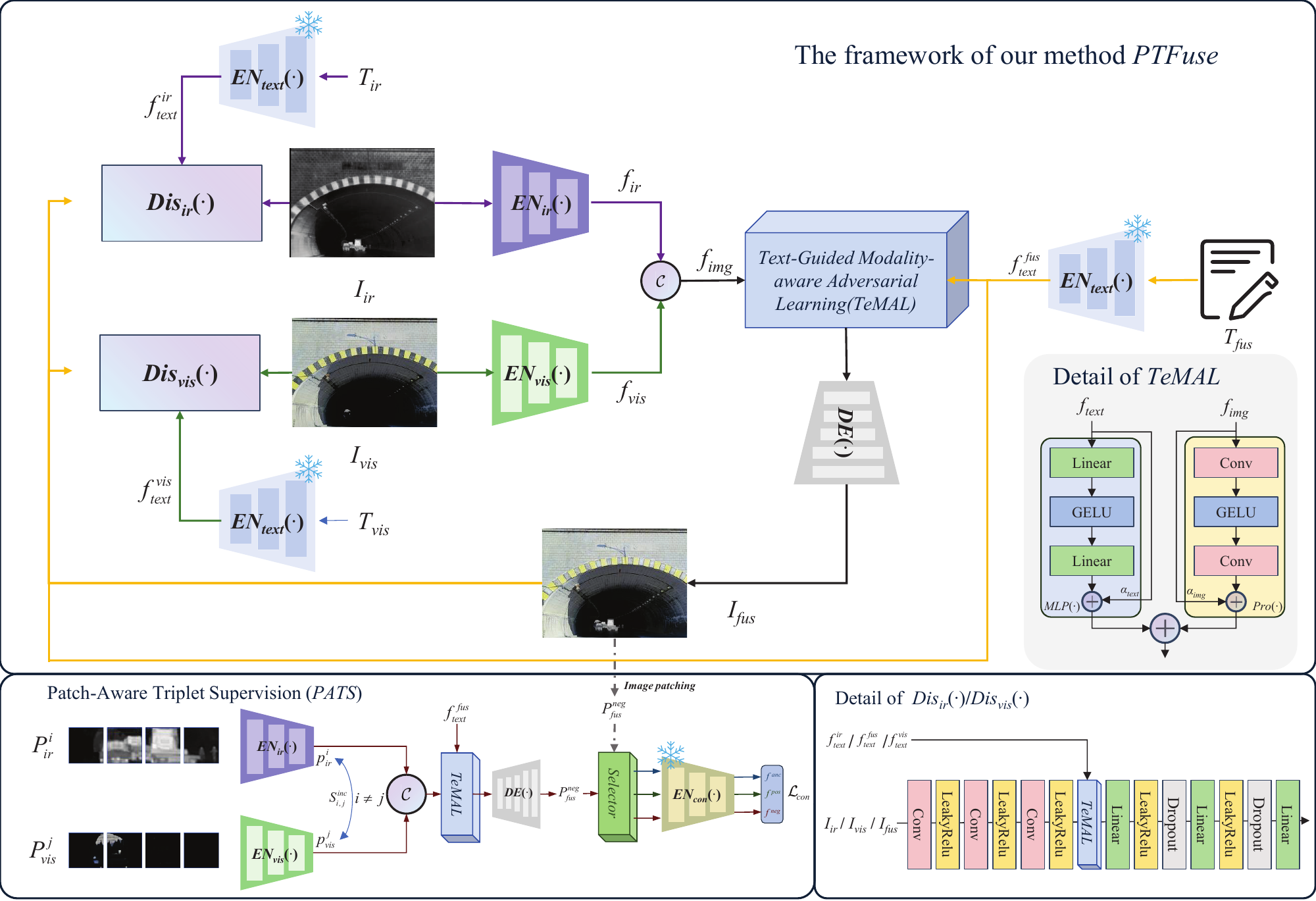}
  \caption{The framework of our proposed \textit{PTFuse}.}
  \label{fig:method}
\end{figure*}

\begin{figure}[!t]
  \centering
  \includegraphics[width=\columnwidth]{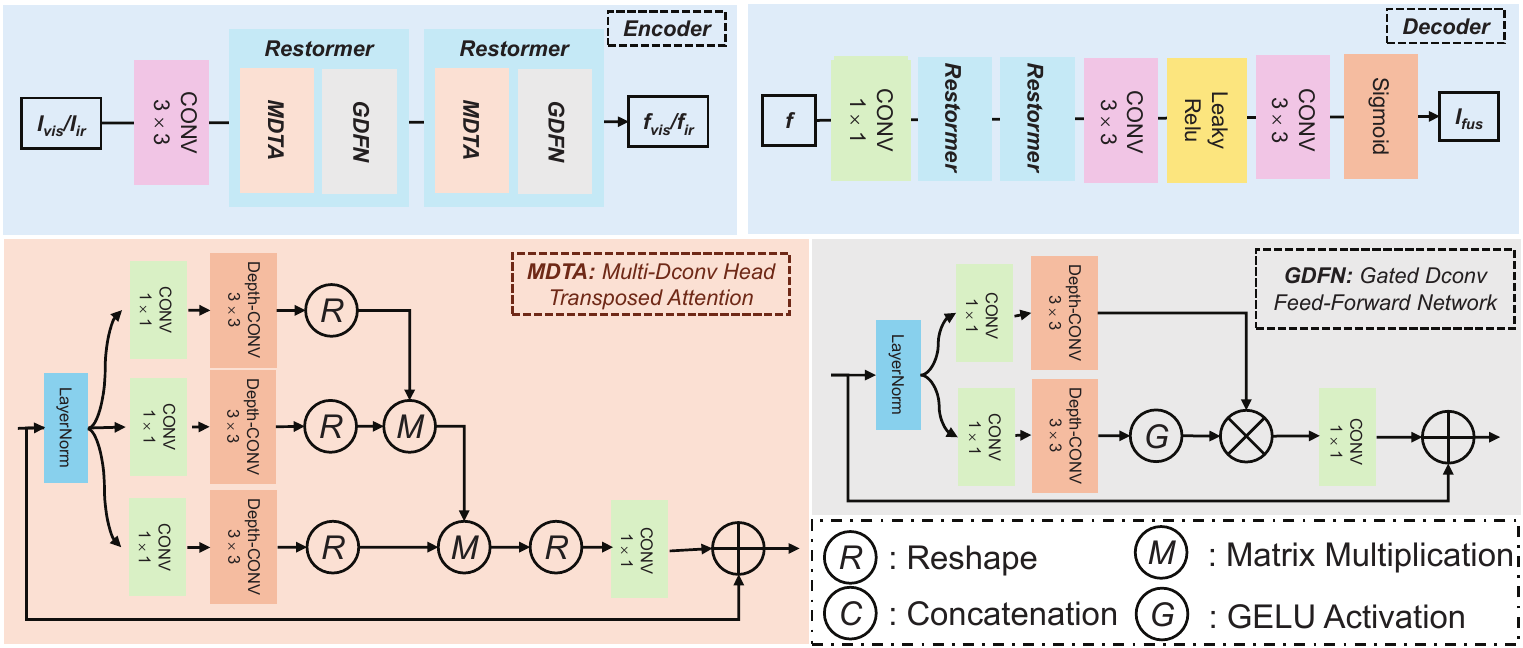}
  \caption{The detail of the encoder and decoder.}
\label{fig:en_de}
\end{figure}

\section{METHODOLOGY}
\subsection{Overview}

As illustrated in Fig.~\ref{fig:method}, the proposed method \textit{PTFuse} is built upon a unified GAN-based architecture trained in an end-to-end manner. The backbone comprises a dual-stream encoder and a decoder. The infrared image $ I_{\text{ir}}$ and visible image $ I_{\text{vis}}$ are first mapped by their respective encoders $ \module{EN}_{\text{ir}}(\cdot) $ and $ \module{EN}_{\text{vis}}(\cdot) $ into latent features, which are concatenated to form the initial visual representation $ f_{\text{img}} $ (see the architecture detailed in Fig.~\ref{fig:en_de}). 

We incorporate text prompts into the adversarial learning framework to fundamentally instill \textit{modality awareness}. Specifically, a text encoder $\module{EN}_{\text{text}}(\cdot)$ extracts features from the fusion prompt $T_{\text{fus}}$, serving as the semantic reference for the `third-party' modality. The guided representation $f$ is then decoded by $\module{DE}(\cdot)$ to generate $I_{\text{fus}}$ (see the architecture detailed in Fig.~\ref{fig:en_de}). Crucially, to enforce this distinct identity, the generator is trained adversarially against modality-specific discriminators, $\module{Dis}_{\text{ir}}(\cdot)$ and $\module{Dis}_{\text{vis}}(\cdot)$. Conditioned on prompts $T_{\text{ir}}$ and $T_{\text{vis}}$, these discriminators ensure that the fused output adheres to the specific modality construction rather than passively preserving source content (details in Section~\ref{sec:idea1}).
To prevent the fused image from the unexpected wrong patterns in the `third-party' modality, we introduce a triplet-based self-supervision mechanism. This mechanism explicitly identifies the regions that are susceptible to modal incompatibility from a patch perspective, characterized by the $P_{\text{fus}}^{\text{anc}}$. Next, we perform triplet supervision by constructing a valid positive set $\Psi_{\text{pos}}$ and a deceptive negative set $\Phi_{\text{neg}}$. To ensure the model effectively differentiates between these sets, a contrastive loss $\mathcal{L}_{\text{con}}$ is utilized to reduce the likelihood of wrong `third-party' patterns emerging (see details in Section~\ref{sec:idea2}).
\subsection{Text-Guided Modality-aware Adversarial Learning (TeMAL)}\label{sec:idea1}

\subsubsection{Motivation: From Content Awareness to Modality Awareness}
As previously mentioned, the nature of unsupervised fusion would not provide a clear optimization direction for the `third-party' modality, which raises the fundamental question of how to guide the model to construct a distinct modality identity rather than simply blending source features.

\begin{figure}[!t]
  \centering
  \includegraphics[width=\columnwidth]{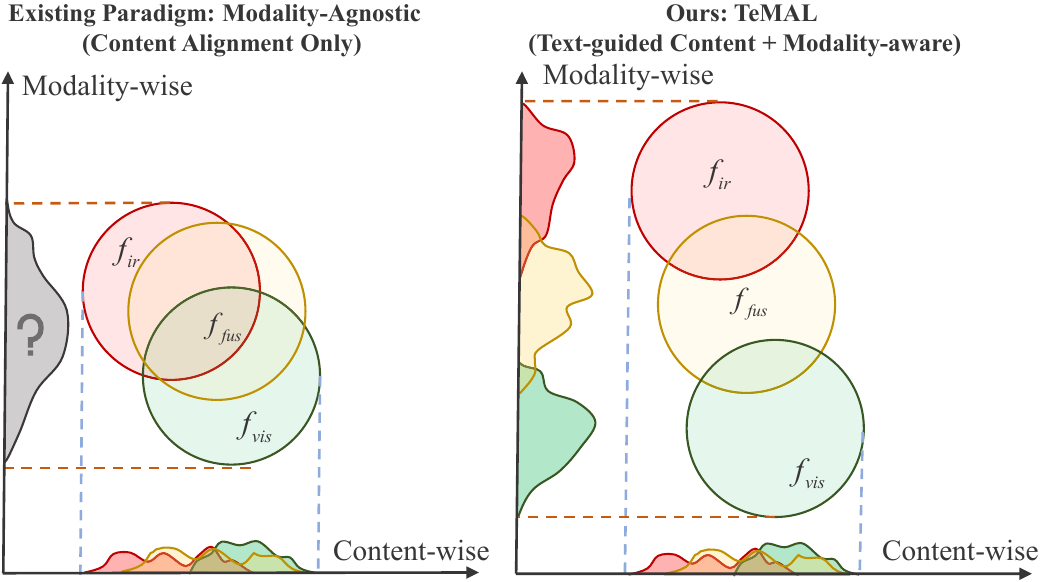}
  \caption{Illustration of the \textit{TeMAL} module's modality awareness. While existing paradigms (Left) focus on merging source content but fail to investigate modality-specific attributes, our \textit{TeMAL} (Right) prioritizes \textit{modality awareness} by using textual prompts as a precise semantic definition. This approach enables the explicit identification of the intrinsic attributes linked to the visible-infrared fused modality, distinguishing it from simple feature aggregation.}
\label{fig:idea1}
\end{figure}

The proposed strategy addresses this concern by aiming to cultivate the competencies that are essential for the learning process. The main aim is to enhance the model's emphasis on the unique characteristics of the fused modality, a concept referred to as \textit{modality awareness}. Additionally, the fusion model must identify the significant differences between the fused results and their original counterparts in the perspective of modalities (see Fig.~\ref{fig:idea1}). This objective has been achieved through the integration of textual prompts within adversarial learning, facilitating the emergence of the `third-party' modalities.

\subsubsection{Modality-Aware Semantic Projection via CLIP Pre-trained Model}

To address the \textit{Intrinsic Modal Incompatibility}, we utilize the CLIP text encoder~\cite{radford2021learning} to introduce an external semantic reference. Rather than relying solely on visual inputs, which may suffer from modality bias, textual prompts allow us to explicitly characterize the desired attributes of the fused image. In this context, the text serves as a robust semantic basis, guiding the model to establish \textit{modality awareness} distinct from the source images.

Given a fusion-oriented prompt $T_{\text{fus}}$, the CLIP text encoder $\module{EN}_{\text{text}}(\cdot)$ maps it into a semantic feature $f_{\text{text}}^{\text{fus}}$. Likewise, modality-specific prompts $T_{\text{ir}}$ and $T_{\text{vis}}$ are encoded into $f_{\text{text}}^{\text{ir}}$ and $f_{\text{text}}^{\text{vis}}$:
\begin{equation}
  f_{_{text}}^{mod} = EN_{text}(T_{mod}), \quad \text{mod}\in\{\text{ir},\text{vis},\text{fus}\}.
\end{equation} 

These textual features are injected into both the generator and the discriminators to serve as the semantic specification during training. However, while CLIP establishes a robust semantic baseline, its pre-training on general natural imagery creates a distribution shift when applied to the unique physics of infrared thermal radiation or the specific characteristics of the fused representation. To bridge this domain gap and map the pretrained semantic priors into the specific feature space of the fusion task, we introduce lightweight adaptive modules:
\begin{equation}
  f_{text}^{MLP} = MLP(f_{text}), \quad
  f_{mod}^{Pro} = Pro(f_{mod}),
\end{equation}
where $\module{MLP}(\cdot)$ adapts textual features to the fusion task and $\module{Pro}(\cdot)$ projects visual features into a semantically compatible space. Here, the subscript mod serves as a generic modality indicator, i.e., $mod \in {ir, vis, fus}$. Specifically, $f_{\text{ir}}$ and $f_{\text{vis}}$ denote the encoded source features, whereas the fused representation $f_{\text{fus}}$ is constructed via concatenation:
\begin{equation}
  f_{\text{fus}} = \boldsymbol{\mathcal{C}} ( \module{EN}_{\text{ir}}(I_{\text{ir}}), \module{EN}_{\text{vis}}(I_{\text{vis}}) ),
\end{equation}
where $\boldsymbol{\mathcal{C}}(\cdot)$ denotes the concatenation operation along the channel dimension.

To clarify, the $\module{Pro}(\cdot)$ and $\module{MLP}(\cdot)$ are implemented as separate entities utilizing two convolutional layers and a two-layer fully connected network, which includes the $\module{GELU}(\cdot)$ activation function. The intricacy of these structures has been considered feasible, thereby satisfying the lightweight requirements essential for real-time deployment on resource-constrained IoT edge nodes. A similar design can be easily found in the recent text-guided fusion frameworks, such as Text-IF~\cite{yi2024text}, PromptF~\cite{liu2024promptfusion}, and TextFusion~\cite{cheng2025textfusion}.
 
We freeze the CLIP text encoder during training and only update the adapters. This strategy ensures that CLIP provides a stable semantic foundation, while the adaptive modules specialize in mapping these generalized priors to the specific statistics of the fusion domain.

\subsubsection{Adaptive Residual Integration of Semantic Priors} 
In our framework, adversarial learning operates in a latent semantic space jointly formed by visual and textual features. Prior studies often rely on either direct concatenation or simple linearity~\cite{yi2024text,cheng2025textfusion}. While simple, such `hard' fusion mechanisms risks discarding the pretrained general knowledge, as they rigidly mix the semantic priors with specific task features without accounting for their varying importance.

To address this, we propose a residual-like soft fusion strategy that injects the semantic specification adaptively. Our design fuses original and adapted features with learnable coefficients:
\begin{equation}
  f = \boldsymbol{\mathcal{F}} ( \alpha_{img} f_{img}^{Pro} + \module{Pro}(f_{img}), \alpha_{text} f_{text}^{MLP} + \module{MLP}(f_{text}) )
  \label{eq:alpha_text_img}
\end{equation}
where $\alpha_{\text{img}}$ and $\alpha_{\text{text}}$ are learnable parameters. This residual-like structure allows the model to dynamically balance the reliance on the semantic specification versus the raw visual data.

The fused feature $f$ serves distinct roles depending on the network component. In the generator, the module integrates the concatenated infrared and visible features with the global fusion prompt feature derived from $T_{fus}$. The resulting joint feature $f$ is then decoded to reconstruct the final fused image:
\begin{equation}
  I_{\text{fus}} = DE(f).
\end{equation}

For the discriminators, this adaptive integration mechanism serves as the core for validating modality alignment. We employ two discriminators, $Dis_{ir}$ and $Dis_{vis}$, to scrutinize whether the generated images adhere to the attribute definitions provided by the text. Each discriminator operates on an input image and its corresponding text guidance. It first extracts visual features and integrates them with the semantic basis $f_{text}^{mod}$ using the proposed module $\boldsymbol{\mathcal{F}}$. Subsequently, a prediction head $\mathcal{H}$ composed of linear layers maps the joint feature to a scalar modality compatibility score. Formally, for a target modality, the discrimination process is defined as:
\begin{equation}
  Dis(I_{mod}, f_{text}^{mod}) = \mathcal{H}(\boldsymbol{\mathcal{F}}(f_{img}^{mod}, f_{text}^{mod}))
\end{equation}
where $I_{mod}$ denotes the input image, representing either the real source image or the generated fused result.

\subsubsection{Modality-Aware Dual Adversarial Learning with Modality-Specific Text Prompts} 

To explicitly enforce \textit{modality awareness}, we employ modality-specific text prompts to facilitate adversarial training. In contrast to conventional adversarial discriminators, our approach integrates the relevant text features alongside the visual inputs into the adversarial objectives. We define two distinct discriminator losses for the infrared and visible modalities as follows:
\begin{equation}
\begin{aligned}
\mathcal{L}_{Dis_{ir}} &= - \mathbb{E}[\log \sigma (Dis_{ir}(I_{ir},f_{text}^{ir}))] \\
&\quad - \mathbb{E}[\log (1 - \sigma (Dis_{ir}(I_{fus},f_{text}^{fus})))],
\end{aligned}
\label{eq:dis_ir_loss}
\end{equation}
\begin{equation}
\begin{aligned}
\mathcal{L}_{Dis_{vis}} &= - \mathbb{E}[\log \sigma (Dis_{vis}(I_{vis},f_{text}^{vis}))] \\
&\quad - \mathbb{E}[\log (1 - \sigma (Dis_{vis}(I_{fus},f_{text}^{fus})))],
\end{aligned}
\label{eq:dis_vis_loss}
\end{equation}
where $ \sigma(\cdot) $ denotes the sigmoid function. 

In our design, the prompt of fused images provides a discrepancy guidance for the \textit{TeMAL} module to distinguish the fused modality from both source modalities. As a result, in the adversarial learning process, the generator aims to enhance the distribution similarity between the text prompts $f_{fus}$ and the fused images $I_{fus}$. Following this principle, the generator's adversarial loss is designed to encourage both discriminators to classify the fused image as fake:
\begin{equation}
 \begin{aligned}
  \mathcal{L}_{adv} = - \mathbb{E}[&\lambda_{ir}\log \sigma (Dis_{ir}(I_{fus},f_{text}^{fus})) \\
 &+ \lambda_{vis}\log \sigma (Dis_{vis}(I_{fus},f_{text}^{fus}))]
 \end{aligned}
 \label{eq:adv_loss}
\end{equation}
where $\lambda_{ir}$ and $\lambda_{vis}$ are hyperparameters that control the modality preference.
\subsection{Patch-Aware Triplet Supervision (PATS)}\label{sec:idea2}
\subsubsection{Motivation: Eliminating Wrong `Third-Party' Patterns}

We identify the presence of wrong `third-party' patterns, wherein the regions exhibit significant responses from the source modality, such as excessive exposure in the visible image or pronounced thermal radiation in the infrared one. In these regions, the predominant response of one modality would dominate the fusion process, resulting in results that closely resemble the leading single source instead of demonstrating accurate `third-party' characteristics.

\begin{figure}[!t]
  \centering
  \includegraphics[width=\columnwidth]{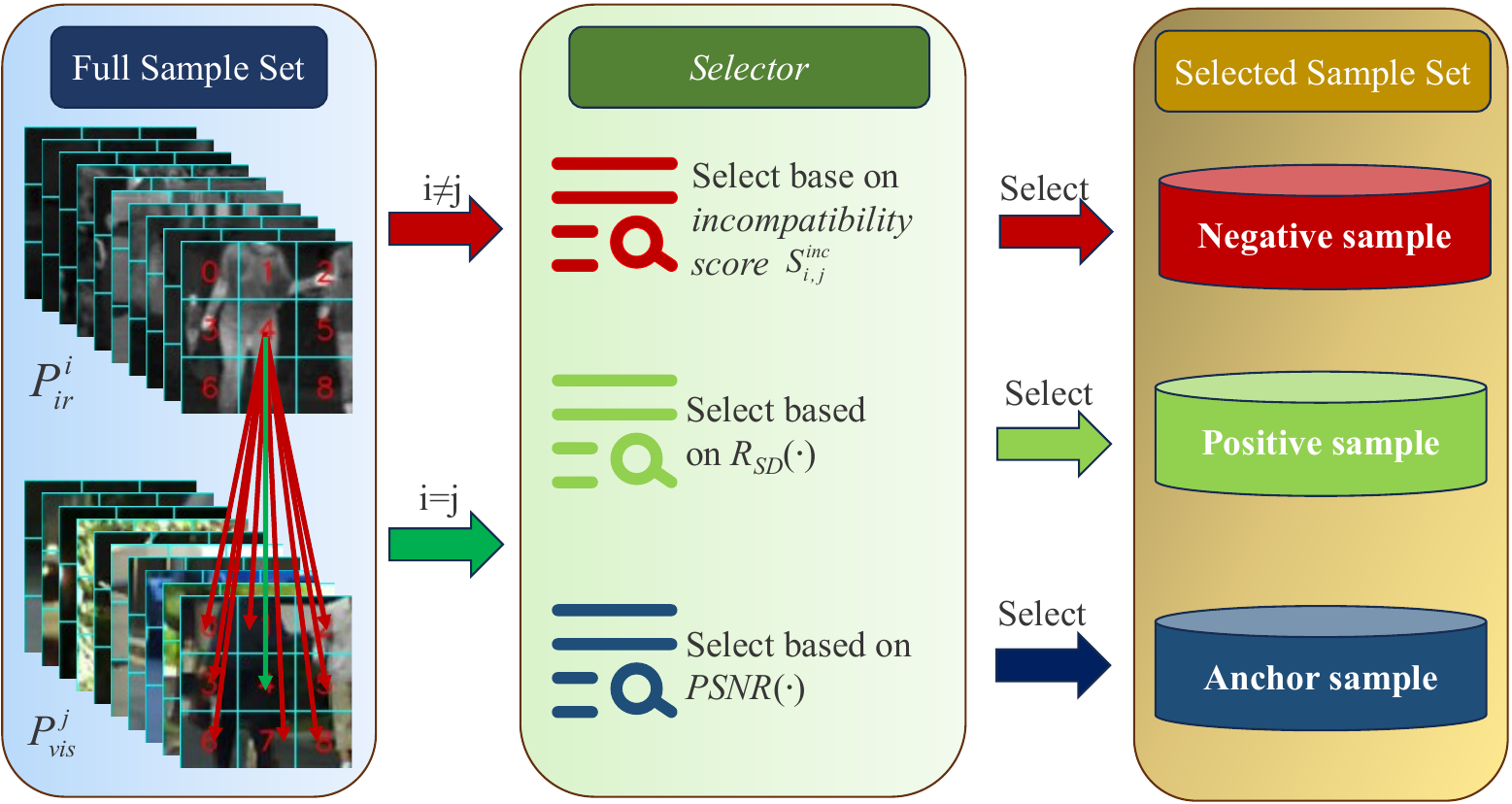}
  \vspace{-0.1in}
  \caption{Illustration of the \textit{PATS} strategy. To address local feature incompatibility, we aim to filter out incoherent feature mixtures. Specifically, we construct negative samples using patches from spatially mismatched regions ($i \neq j$). By penalizing the similarity between these mismatched pairs, the network learns to reject ambiguous noise and maintain structural alignment with the source content.}
  \label{fig:idea2}
\end{figure}

In light of this issue, we have redirected our efforts toward minimizing the occurrence of wrong `third-party' patterns. To mitigate the presence of this wrong pattern, we identify these regions from a patch perspective and propose the use of self-supervision to avert the emergence of this problem (refer to Fig.~\ref{fig:idea2}).

\subsubsection{High-Information Fused Patch Selection} 
The patch where the `third-party' modality is most likely to deviate towards wrong patterns is typically located in the areas with significant modality differences, which are often characterized by rich textures and complex structures. We refer to these areas as high-information regions, and have identified them at the patch level with the assessments of structural complexity.

The high-information patches are selected by the following steps. The infrared image $ I_{\text{ir}} \in \mathbb{R}^{1 \times H \times W} $ and visible image $ I_{\text{vis}} \in \mathbb{R}^{1 \times H \times W} $ are first divided into non-overlapping patches with $ n \times n $ resolution, yielding $ N = \frac{H}{n} \times \frac{W}{n} $ patches in total. Each patch is defined as
\begin{equation}
  \label{eq:patch_def}
P_{\text{ir}}^{i} = \mathcal{S}(I_{\text{ir}}, i), \quad
P_{\text{vis}}^{i} = \mathcal{S}(I_{\text{vis}}, i), \quad
i \in \{1,2,\dots,N\}
\end{equation}
where $\mathcal{S}(\cdot, i)$ extracts the $i$-th patch.

For the same index $i$, the fused patch is obtained as:
\begin{equation}
  \label{eq:fus_patch_same}
P_{\text{fus}}^{i,i} = G(P_{\text{ir}}^{i}, P_{\text{vis}}^{i}; T_{\text{fus}}).
\end{equation}

We employ the standard deviation (SD) response to quantify the structural complexity of each patch:
\begin{equation}
R_{\text{SD}}(P_{\text{fus}})=\sqrt{\frac{1}{n^{2}}\sum_{x=1}^{n}\sum_{y=1}^{n}\big(P_{\text{fus}}(x,y)-\mu\big)^{2}},
\end{equation}
where $P_{\text{fus}}(x,y)$ is the pixel value and $\mu$ is the mean intensity. A larger $R_{\text{SD}}$ indicates richer texture and higher entropy. We select the patch with the Top-1 saliency as the anchor, treating it as the most significant patch where wrong patterns are likely to occur:
\begin{equation}
P_{\text{fus}}^{\text{anc}}= P_{\text{fus}}^{i,i},
\end{equation}
where $i$ is obtained following:
\begin{equation}
  i = \mathop{\mathrm{Top}}\nolimits_{1} \left\{ R_{\text{SD}}\left(P_{\text{fus}}^{i,i}\right) \mid i=1,2,\ldots,N \right\}.
\end{equation}
It is suggested that selecting the patch with the highest SD response as the anchor facilitates subsequent triplet-based self-supervision, which aims to mitigate the emergence of wrong `third-party' patterns in local regions. This design functions as an additional mechanism alongside the comprehensive improvement of the fused image, which is ensured by the objectives implemented across the entire image. 
\subsubsection{Pseudo-Fused Patches Synthesis to Simulate Modal Incompatibility} 
\begin{figure}[!t]
  \centering
  \includegraphics[width=\columnwidth]{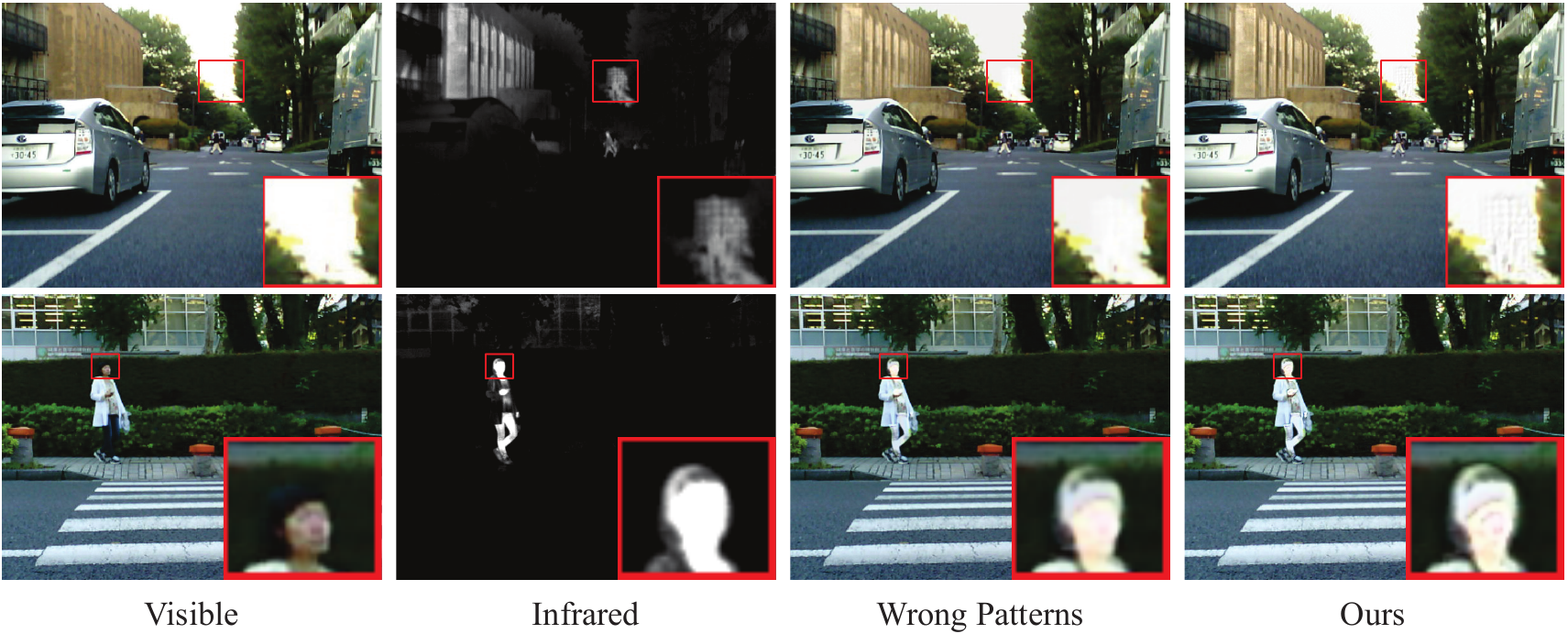}
  \vspace{-0.1in}
  \caption{The visualization of the wrong pattern. Top row: Overexposure happens in the fused patch because the wrong patterns arise in the patch where the visible response is dominant. Bottom row: The incorrect patterns appear in the area where the infrared response is predominant, resulting in a patch that lacks face distinctive details.}
  \label{fig:wrong_pattern}
\end{figure}

Due to the fact that the `third-party' modality is desired to be distinct from both source modalities, the modality similarity of the fused patch should not be extremely similar to either of the source one. Observations indicate that patches exhibiting wrong `third-party' patterns tend to semantically resemble both source modalities, while their content visually aligns with one of them. In this study, we have simulated wrong `third-party' patterns by synthesizing pseudo-fused patches derived from semantically mismatched source patches. These deceptive samples are employed to explicitly penalize the model, preventing convergence to these wrong patterns (as shown in Fig.~\ref{fig:wrong_pattern}). 

For distinct indices $i$ and $j$ ($i\neq j$), the pseudo-fused patches are explicitly defined as:
\begin{equation}
P_{\text{fus}}^{i,j} = G(P_{\text{ir}}^{i}, P_{\text{vis}}^{j}; T_{\text{fus}}).
\label{eq:fus_patch_diff}
\end{equation}

We have further calculated the incompatibility score $S_{i,j}^{inc}$ for the $P_{\text{ir}}^{i}$ and $P_{\text{vis}}^{j}$ following:
\begin{equation}
S_{i,j}^{inc} = 1 - \frac{p_{\text{ir}}^i \cdot p_{\text{vis}}^j}{\|p_{\text{ir}}^i\| \|p_{\text{vis}}^j\|},
\label{eq:incompatibility}
\end{equation}
where $p_{\text{ir}}^i = EN_{\text{ir}}(P_{\text{ir}}^i)$ and $p_{\text{vis}}^j = EN_{\text{vis}}(P_{\text{vis}}^j)$ denote the latent features extracted by the respective encoders. After this operation, the most deceptive pseudo-fused patches are selected to form the final incompatibility set:
\begin{equation}
{\Phi}_{neg} = \{ P_{\text{fus}}^{i,j} \mid (i,j) \in \mathop{\mathrm{Top}}\nolimits_{K_{\mathrm{neg}}} \{ (i,j) \mid -S_{i,j}^{inc}, i \ne j \} \}.
\label{eq:neg_set}
\end{equation}
\subsubsection{Triplet-Based Self-Supervision} Besides the negative samples, we have selected the positive samples from the pixel-level, which is achieved by comparing the pixel-level similarity between the anchor and other candidate patches. Specifically, we compute the PSNR between the anchor $P_{\mathrm{fus}}^{\mathrm{anc}}$ and other candidate patches $P_{\mathrm{fus}}^{m,m}$ (where $m$ is not the anchor index). The Top-$K_{\text{pos}}$ patches with the highest scores are selected to form the positive set:
\begin{equation}
  \Psi_{\text{pos}} = \{ P_{\text{fus}}^{m,m} \mid m \in \mathop{\mathrm{Top}}\nolimits_{K_{\text{pos}}} \{ \mathrm{PSNR}(P_{\mathrm{fus}}^{\mathrm{anc}}, P_{\mathrm{fus}}^{m,m}) \} \}.
  \label{eq:pos_set}
\end{equation}

With both positive and negative samples established, we proceed to formulate the triplet supervision. We construct triplets $\mathcal{T} = \{ (P_{\text{fus}}^{\text{anc}}, P_{\text{fus}}^{pos}, P_{\text{fus}}^{neg}) \}$ consisting of the high-information anchor, valid positive, and deceptive pseudo-fused patches. 
To implement the constraints, we utilize a fixed CLIP image encoder, $\mathrm{EN}_{\text{con}}(\cdot)$, to map these patches into a discriminative embedding space:
\begin{equation}
  {\textit{f}}^{t} = \mathrm{EN}_{con}(P_{fus}^{t}), \quad t\in \{{\text{anc},\text{pos},\text{neg}} \}.
  \label{eq:feature_extract}
\end{equation}
To enable the contrastive learning, we compute the cosine similarities between the anchor-positive and anchor-negative pairs in this space:
\begin{equation}
  S_i^{{\rm{pos}}} = \frac{{{f^{anc}} \cdot f^{pos}}}{{\left\| {{f^{anc}}} \right\|\left\| {f^{pos}} \right\|\tau }}, \quad
  S_i^{neg} = \frac{{{f^{anc}} \cdot f^{neg}}}{{\left\| {{f^{anc}}} \right\|\left\| {f^{neg}} \right\|\tau }}.
  \label{eq:cosine_sim}
\end{equation}
$\tau$ is a temperature parameter that controls the concentration level of the distribution. The objective is to maximize the similarity between the anchor and positive samples while minimizing it with respect to the negative samples:
\begin{equation}
  \mathcal{L}_{\text{con}} = -\frac{1}{K_{\text{pos}}}\sum_{i=1}^{K_{\text{pos}}}
  {\log \left( 
    \frac{\exp(S_i^{\text{pos}})}{\exp(S_i^{\text{pos}}) +
    \sum_{j=1}^{K_{\text{neg}}}\exp(S_j^{\text{neg}})}
    \right)}.
\end{equation}

\subsection{Loss Function}

In addition to the aforementioned constraints, we incorporate several widely used losses in image fusion to ensure the overall quality of the fused output. The combined image-level loss is defined as
\begin{equation}
  {{\cal L}_{img}} = {{\cal L}_{ssim}} + {{\cal L}_{grad}} + {{\cal L}_{int}}.
\end{equation}
\textbf{\textit{Intensity Loss:}} ${{\cal L}_{{\mathop{\rm int}} }}$ aligns the fused image with the element-wise maximum intensity of the input modalities via an $\ell{1}$ constraint:
\begin{equation}
  {{\cal L}_{{\mathop{\rm int}} }} = {\left\| {{I_{fus}} - \max ({I_{ir}},{I_{vis}})} \right\|_1}
\end{equation}
\textbf{\textit{Gradient Loss:}} ${{\cal L}_{grad}}$ preserves edge sharpness by comparing Sobel gradients:
\begin{equation}
  {{\cal L}_{grad}} = {\left\| {\nabla {I_{fus}} - \max (\nabla {I_{ir}},\nabla {I_{vis}})} \right\|_1}
\end{equation}
\textbf{\textit{Structural Similarity Loss:}} ${{\cal L}_{ssim}}$ maintains structural fidelity using SSIM~\cite{wang2002universal}:
\begin{equation}
  {{\cal L}_{ssim}} = 1 - SSIM\left( {{I_{fus}},{I_{ir}}} \right) + 1 - SSIM\left( {{I_{fus}},{I_{vis}}} \right)
\end{equation}
The total objective is
\begin{equation}
  {{\cal L}_{total}} = {\lambda _1}{{\cal L}_{{\rm{img}}}} + {\lambda _2}{{\cal L}_{adv}} + {\lambda _3}{{\cal L}_{con}}
\end{equation}
where $\lambda_{1}$, $\lambda_{2}$, and $\lambda_{3}$ are weighting coefficients.

\begin{table*}[!ht]
  \centering
  \caption{Quantitative comparison of different methods. The \colorbox{bestcolor}{best} and \colorbox{secondcolor}{second best} results are highlighted.}
  \label{tab:main_comparison}
  \resizebox{\textwidth}{!}{%
  \renewcommand{\arraystretch}{1.1}
  \setlength{\tabcolsep}{4pt}
  \begin{tabular}{l |cccccc|cccccc|cccccc}
  \toprule
  \multirow{2}{*}{\textbf{Methods}} & \multicolumn{6}{c|}{\textbf{MSRS Dataset}~\cite{tang2022piafusion}} & \multicolumn{6}{c|}{\textbf{FMB Dataset}~\cite{liu2022target}} & \multicolumn{6}{c}{\textbf{M$^3$FD Dataset}~\cite{liu2022target}} \\
  \cmidrule(lr){2-7} \cmidrule(lr){8-13} \cmidrule(lr){14-19}
   & VIF & EN & SD & SF & AG & EI & VIF & EN & SD & SF & AG & EI & VIF & EN & SD & SF & AG & EI \\
  \midrule
  LRRNET (TPAMI'23) & 0.7236 & 6.4892 & 31.3504 & 8.2310 & 2.7617 & 30.2906 & 0.5419 & \cellcolor{bestcolor}6.9866 & \cellcolor{secondcolor}37.2790 & 8.8374 & 2.5663 & 29.5013 & 0.4985 & 6.8867 & 33.4752 & 9.6114 & 2.9925 & 33.2738 \\
  CDDFuse (CVPR'23) & 1.0483 & 6.7140 & 42.9293 & 11.8850 & \cellcolor{secondcolor}3.9229 & 43.2560 & 0.9008 & 6.7348 & 35.9329 & \cellcolor{secondcolor}14.9651 & \cellcolor{secondcolor}4.4930 & \cellcolor{secondcolor}49.7972 & 0.8208 & 6.8925 & \cellcolor{secondcolor}36.7622 & \cellcolor{secondcolor}15.7059 & \cellcolor{secondcolor}5.2088 & \cellcolor{secondcolor}56.1677 \\
  TGFuse (TIP'23) & 0.9582 & 6.6334 & 42.9980 & 11.4786 & 3.7120 & 41.1441 & 0.8848 & 6.6099 & 31.7239 & 14.1567 & 4.2269 & 47.3300 & 0.8306 & 6.8018 & 35.4164 & 14.5933 & 4.8781 & 53.1044 \\
  DDFM (ICCV'23) & 0.7412 & 6.1748 & 28.9167 & 7.3869 & 2.5132 & 28.0338 & 0.1034 & 6.6429 & 30.5530 & 9.1393 & 2.8264 & 31.6613 & 0.6083 & 6.7181 & 30.4924 & 9.1932 & 3.1877 & 34.9672 \\
  DDBF (CVPR'24) & 0.8618 & 6.7352 & 41.1642 & \cellcolor{bestcolor}12.5340 & 3.7184 & \cellcolor{secondcolor}43.7947 & 0.4570 & 5.2717 & 28.2674 & 14.1312 & 3.6106 & 42.2812 & 0.4861 & 5.2895 & 21.5328 & 14.4942 & 3.9543 & 44.9443 \\
  EMMA (CVPR'24) & 1.0229 & 6.7198 & 43.9853 & 11.6032 & 3.7766 & 41.9874 & 0.9144 & 6.7184 & 35.1061 & 14.1326 & 4.3875 & 48.9074 & 0.8341 & 6.8621 & 36.4675 & 14.9450 & 5.1278 & 55.4609 \\
  Text-IF (CVPR'24) & \cellcolor{secondcolor}1.0775 & \cellcolor{secondcolor}6.7866 & 42.9689 & 11.4112 & 3.7790 & 42.0606 & \cellcolor{bestcolor}0.9353 & 6.6954 & 35.0029 & 12.9427 & 4.0058 & 45.4567 & \cellcolor{bestcolor}0.8884 & \cellcolor{secondcolor}6.8927 & 36.3843 & 14.4388 & 4.8766 & 53.3129 \\
  FreqGAN (TCSVT'25) & 0.7965 & 6.5327 & 41.2643 & 10.1768 & 3.1750 & 35.7695 & 0.6460 & 6.6970 & 32.0891 & 9.9226 & 2.9573 & 34.1592 & 0.6052 & 6.7340 & 31.3295 & 9.7806 & 3.3265 & 37.3263 \\
  TextFusion (InfF'25) & 0.8560 & 6.6345 & \cellcolor{bestcolor}44.3498 & 10.6853 & 3.4219 & 39.5173 & 0.8213 & 6.5024 & 29.5681 & 14.4248 & 4.2427 & 48.0408 & 0.6510 & 6.5874 & 32.2531 & 14.5583 & 4.6458 & 51.1245 \\
  PromptF (JAS'25) & 1.0222 & 6.6409 & 42.2438 & 11.0906 & 3.5051 & 39.1930 & 0.8740 & 6.6264 & 33.5350 & 13.7437 & 4.0463 & 45.1289 & 0.7933 & 6.7997 & 34.7527 & 13.5858 & 4.4993 & 48.9796 \\
  \textbf{PTFuse} (Ours) & \cellcolor{bestcolor}1.0866 & \cellcolor{bestcolor}6.8006 & \cellcolor{secondcolor}44.0214 & \cellcolor{secondcolor}11.9349 & \cellcolor{bestcolor}3.9808 & \cellcolor{bestcolor}44.3087 & \cellcolor{secondcolor}0.9156 & \cellcolor{secondcolor}6.8231 & \cellcolor{bestcolor}38.3918 & \cellcolor{bestcolor}15.1448 & \cellcolor{bestcolor}4.5268 & \cellcolor{bestcolor}50.5642 & \cellcolor{secondcolor}0.8384 & \cellcolor{bestcolor}6.9463 & \cellcolor{bestcolor}38.3980 & \cellcolor{bestcolor}15.9305 & \cellcolor{bestcolor}5.2539 & \cellcolor{bestcolor}56.8797 \\
  \bottomrule
  \end{tabular}
  }
\end{table*}

\begin{figure*}[htbp]
  \centering
  \includegraphics[width=\textwidth]{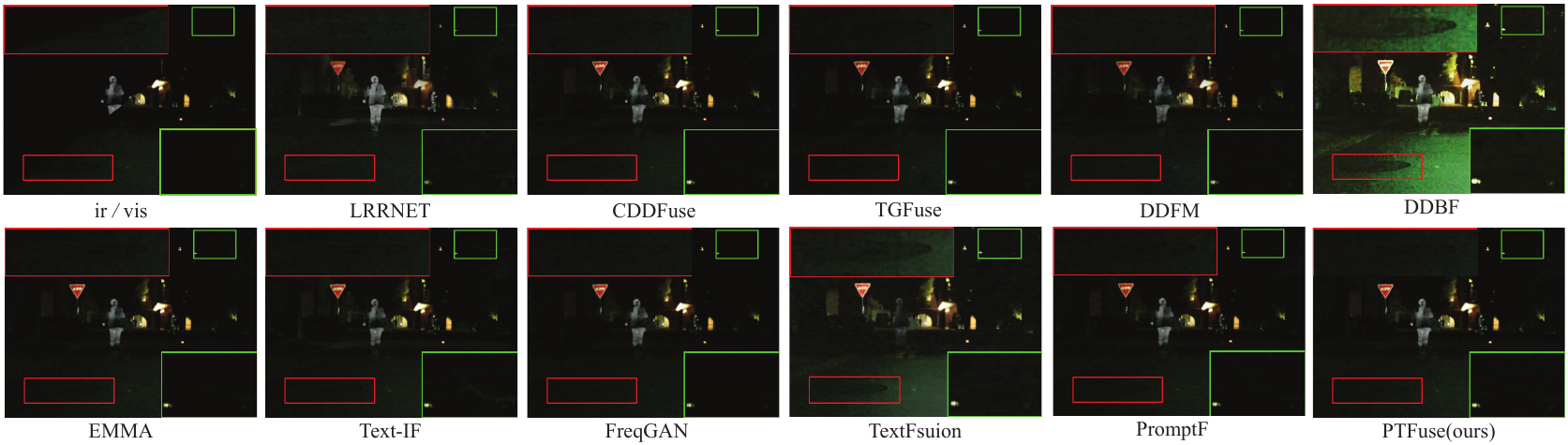}
  \caption{Visual comparison of the `00802N' image from the MSRS~\cite{tang2022piafusion} dataset with baseline methods, captured under extremely low-light conditions.}
  \label{fig:fused_MSRS}
\end{figure*}

\section{EXPERIMENTS}
\subsection{Setup}\label{setup}

\textbf{\textit{Datasets:}} We conduct experiments on three publicly available datasets: MSRS~\cite{tang2022piafusion}, FMB~\cite{liu2023segmif}, and M$^3$FD~\cite{liu2022target}. The MSRS dataset contains 1,444 infrared-visible image pairs with a resolution of $640 \times 480$, and is widely adopted for evaluating infrared-visible image fusion methods. The FMB dataset consists of 1,500 image pairs in total, of which we use the official test set of 280 pairs for evaluation, with a resolution of $800 \times 600$. The M$^3$FD dataset includes 300 image pairs, constituting the full dataset, at a resolution of $1024 \times 768$. The datasets cover multiple real-world scenarios, which ensures that the evaluation reflects the model's performance across diverse environments. 
\textbf{\textit{Training and Testing:}} For validating our model in generalized scenarios, we adopt a cross-dataset evaluation protocol. Besides the evaluation on the MSRS test set (361 pairs), we further assess the model's performance on two external datasets, FMB and M$^3$FD, which contain 280 and 300 image pairs, respectively. This approach allows us to rigorously evaluate the model's generalization capabilities across different datasets. 
\textbf{\textit{Implement Details:}} All experiments are conducted on an NVIDIA GeForce RTX 3090 GPU. The encoder $ \module{EN}_{\text{ir}}(\cdot) $, $ \module{EN}_{\text{vis}}(\cdot) $, and decoder $ \module{DE}(\cdot) $ are based on Restormer~\cite{zamir2022restormer}. During training, input images are randomly cropped to $96 \times 96$, followed by random horizontal and vertical flipping for data augmentation. The model is trained for 100 epochs using the AdamW optimizer with a learning rate of $10^{-4}$, a batch size of 2, and momentum parameters $\beta_1=0.5$ and $\beta_2=0.999$. The weighting coefficients of the loss function are set to $\lambda_1:\lambda_2:\lambda_3=10:1:10$, and the modality preference hyperparameters $\lambda_{ir}$ and $\lambda_{vis}$ are set to 1. In addition, a patch size of $n=32$ is used, with $K_{\text{pos}}=2$ positive samples, $K_{\text{neg}}=8$ negative samples, and the temperature set to $\tau=0.1$.

Following the common pipeline in image fusion studies~\cite{zhao2023cddfuse}, the original RGB images are first converted into the YCbCr color space. The fusion process is performed on the Y channel, while the final fused image is reconstructed by combining the fused Y channel with the Cb and Cr components from the original visible image.

\textbf{\textit{Prompt Configurations:}} Our text is all based on the following template:

\begin{itemize}
  \item A/An \textbf{$\mathcal{M}$} image, which \textbf{$\mathcal{D}$}.
\end{itemize}

It is noted that for each modality $\mathcal{M}$, the description $\mathcal{D}$ is aligned with that of the corresponding discriminator. As a consequence, there are solely three prompts for the three modalities: infrared, visible, and fused. For example, the infrared image is described as ``An infrared image, which reflects the heat signature of objects, highlights salient targets with high thermal contrast.", while the visible image is described as ``A grayscale visible image, which contains detailed texture and structural features, provides rich scene information.". For the fused image, the description is ``A fused infrared-visible image, which combines thermal and texture information, improves overall image quality.". This design enables the text to effectively guide the discriminators in focusing on key information associated with the modalities.

\textbf{\textit{Evaluation Protocols:}} To evaluate the performance of our method, we selected ten recently published state-of-the-art (SOTA) methods as baselines for comparison. In order to facilitate a thorough comparison of our model with a diverse array of competitive methodologies, the chosen baselines encompass the technical strategies prevalent within the current fusion community:

\begin{itemize}
    \item \textbf{GAN-based methods:} TGFuse~\cite{rao2023tgfuse}, FreqGAN~\cite{wang2024freqgan}, and DDBF~\cite{zhang2024dispel};
    \item \textbf{Text-driven methods:} Text-IF~\cite{yi2024text}, PromptF~\cite{liu2024promptfusion}, and TextFusion~\cite{cheng2025textfusion};
    \item \textbf{Other advanced architectures:} LRRNET~\cite{li2023lrrnet}, CDDFuse~\cite{zhao2023cddfuse}, DDFM~\cite{zhao2023ddfm}, and EMMA~\cite{zhao2024equivariant}.
\end{itemize}

We evaluate the quality of fused images using six metrics: Visual Information Fidelity (VIF)~\cite{han2013new}, Entropy (EN)~\cite{roberts2008assessment}, Standard Deviation (SD)~\cite{rao1997fibre}, Spatial Frequency (SF)~\cite{eskicioglu2002image}, Average Gradient (AG)~\cite{cui2015detail}, and Edge Intensity~\cite{liu2024infrared}.

\subsection{Main Experiments}\label{sec:main_experiment}
We conduct extensive experiments on three benchmark datasets. The quantitative results, summarized in Table~\ref{tab:main_comparison}, illustrate the performance comparison between our proposed method and ten state-of-the-art methods.

\textbf{\textit{Comparison with SOTA Methods: }}As shown in Table~\ref{tab:main_comparison}, our method consistently achieves the best or second-best performance across all metrics on all three datasets. Specifically, on the MSRS dataset, PTFuse ranks first in VIF, EN, AG, and EI, while securing the second place in SD and SF. The leading performance in VIF highlights the superior fidelity of our method to human visual perception, while EN, SD, SF, AG, and EI collectively assess texture and detail characteristics from different perspectives. The state-of-the-art results across multiple metrics and datasets confirm the proposed method's robustness and effectiveness in varied settings.

\textbf{\textit{Comparative Methods Analysis:}} 
As shown in the table, the DDFM method, which applies diffusion models to infrared-visible fusion, performs poorly on the complete test sets across all datasets. For instance, on the MSRS dataset, the EN score of DDFM is only 6.1748, whereas other methods exceed 6.4 on this metric. This performance gap arises because DDFM does not involve a dedicated training process; instead, it directly employs a pre-trained model to perform diffusion sampling on the input images. 

In contrast, the CDDFuse method achieves the second-best performance across multiple metrics. Specifically, on each dataset, its results surpass more than half of the evaluated metrics. This advantage can be attributed to its strategy of facilitating high-frequency information fusion through frequency decomposition, which enhances the preservation of fine details and leads to competitive results on SF, AG, and EI.

Compared with Text-IF and our method, although PromptF incorporates prompts into the image fusion process, its performance does not surpass that of prompt-free methods such as EMMA. We attribute this limitation to the design of its negative prompts. Alternatively, Text-IF, and our method place greater emphasis on leveraging text prompts to guide fusion with text-extracted semantic information. Since the effectiveness of contrastive learning is closely tied to the design of negative prompts, this difference largely accounts for the performance gap.

\begin{figure*}[htbp]
  \centering
  \includegraphics[width=\textwidth]{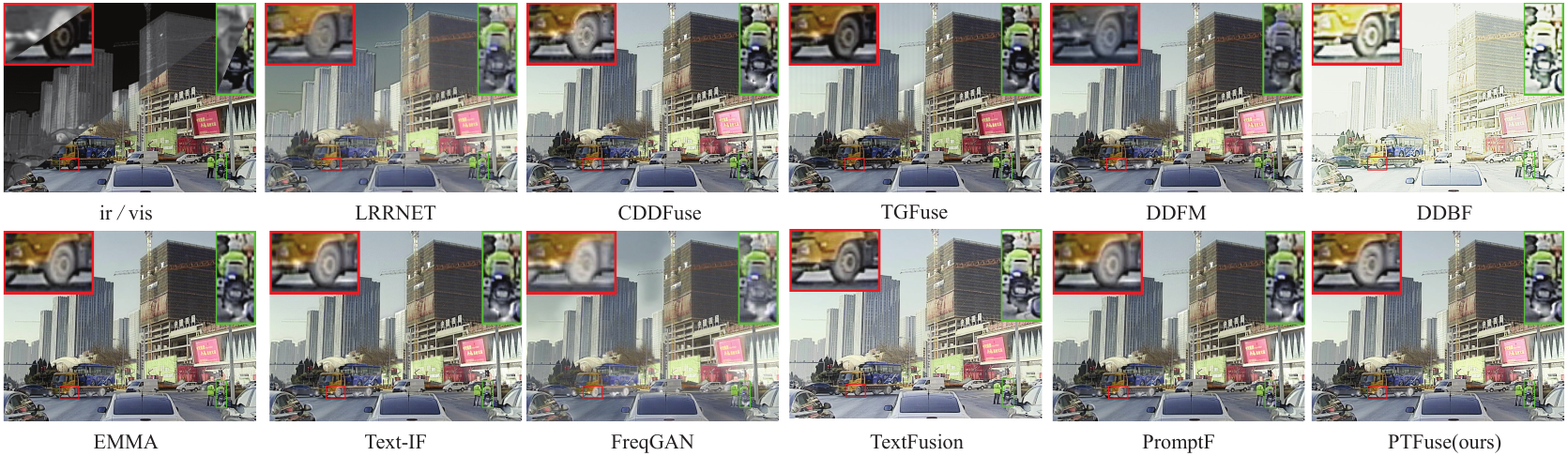}
  \caption{Visual comparison of the `00169' image from the FMB~\cite{liu2023segmif} dataset with baseline methods, representing an autonomous driving scene.}
  \label{fig:fused_FMB}
\end{figure*}
\begin{figure*}[htbp]
  \centering
  \includegraphics[width=\textwidth]{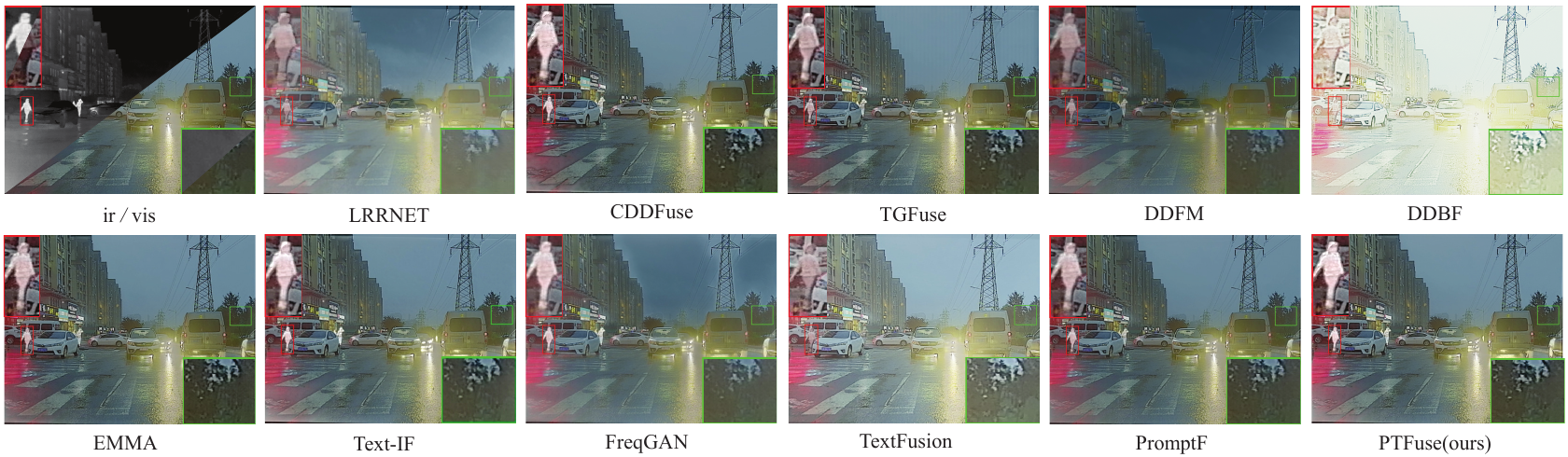}
  \caption{Visual comparison of the `00011' image from the M$^3$FD~\cite{liu2022target} dataset with baseline methods, captured in a rainy scene.}
  \label{fig:fused_M3FD}
\end{figure*}

\textbf{\textit{Robustness Verification Under Extreme Illumination Variation:}} The results on Figure~\ref{fig:fused_MSRS} verify the robustness of our method under extreme illumination conditions. The `00802N' sample from the MSRS dataset was captured in an environment with extremely low light, where comparative methods typically struggle to preserve details, resulting in over-smoothed and obscure regions. In contrast, the fused result of PTFuse illustrates the `third-party' modality's distinct identity, which can be captured by the clear edges and sufficient contrast of the manhole (red box) and tree branches (green box).

\textbf{\textit{Performance Under Cross-Dataset (FMB):}} Unlike low-contrast scenarios, the `00169' sample captures a complex driving scene where objects exhibit distinct traits in both modality. As visualized in Fig.~\ref{fig:fused_FMB}, the constructed `third-party' modality is characterized by the comprehensive retention of both visible details and thermal radiation for individual targets. Specifically, distinct objects such as the truck wheels (red box) and the traffic officer (green box) are not reduced to a single modality feature. Instead, they simultaneously exhibit their specific visible textures and thermal radiation intensities. This coherent integration establishes the unique identity of our fused modality by ensuring that the visual structure and thermal signature of each object are preserved without cancellation.

\textbf{\textit{Performance Under Cross-Dataset (M$^3$FD):}} The `00011' sample from the M$^3$FD dataset was captured under rainy conditions, involving significant signal degradation. As illustrated in Fig.~\ref{fig:fused_M3FD}, the fused result demonstrates a clear enhancement in target perceptibility despite the environmental interference. Specifically, the tree leaves (green box) exhibit rich texture details that are typically lost in infrared image, while the person (red box) retains strong thermal intensity with sharpened contours. This outcome indicates that the `third-party' modality in this context is effectively established by superimposing sharp visible textures onto the thermal structure, ensuring that the targets remain thermally salient while gaining precise structural definition.

The visual results across multiple datasets and scenarios demonstrate that, compared with baseline methods, our approach is well-suited to low-light conditions, preserves fine texture details, and effectively handles high-intensity noise. The fused results retain richer information and exhibit higher visual quality, confirming the effectiveness of our method in integrating complementary multimodal information.

\begin{table*}[!ht]
  \centering
  \renewcommand{\arraystretch}{1.2}
  \setlength{\tabcolsep}{2pt}
  \caption{Quantitative comparison of different methods on the M$^3$FD dataset~\cite{liu2022target}. The \colorbox{bestcolor}{best} and \colorbox{secondcolor}{second best} results are highlighted.}
  \label{tab:detection_M3FD}
  
  \resizebox{\textwidth}{!}{%
      \begin{tabular}{l ccccccc|ccccccc}
      \toprule
      \multirow{2}{*}{\textbf{Methods}} 
      & \multicolumn{7}{c|}{\textbf{mAP@50}} 
      & \multicolumn{7}{c}{\textbf{mAP@50:95}} \\
      \cmidrule(lr){2-8} \cmidrule(lr){9-15}
      & People & Car & Bus & Lamp & Moto & Truck & all
      & People & Car & Bus & Lamp & Moto & Truck & all \\
      \midrule
      Visible 
      & 0.732 & \cellcolor{secondcolor}0.920 & 0.923 & 0.798 & 0.794 & 0.888 & 0.842
      & 0.382 & 0.658 & 0.757 & \cellcolor{secondcolor}0.430 & 0.394 & 0.615 & 0.539 \\
      
      Infrared 
      & \cellcolor{secondcolor}0.825 & 0.890 & 0.873 & 0.677 & 0.730 & 0.854 & 0.808
      & \cellcolor{secondcolor}0.495 & 0.621 & 0.729 & 0.289 & 0.378 & 0.583 & 0.516 \\
      
      LRRNET (TPAMI'23) 
      & 0.815 & 0.910 & 0.911 & 0.820 & 0.779 & 0.878 & 0.852
      & 0.473 & 0.657 & 0.764 & 0.406 & 0.406 & 0.628 & 0.556 \\
      
      CDDFuse (CVPR'23) 
      & 0.815 & 0.919 & 0.915 & 0.821 & \cellcolor{secondcolor}0.808 & \cellcolor{bestcolor}0.900 & \cellcolor{secondcolor}0.863
      & 0.482 & 0.661 & 0.774 & 0.415 & 0.404 & 0.630 & 0.561 \\
    
      TGFuse (TIP'23) 
      & 0.808 & \cellcolor{secondcolor}0.920 & 0.930 & \cellcolor{secondcolor}0.835 & 0.800 & 0.872 & 0.861
      & 0.478 & \cellcolor{secondcolor}0.668 & 0.773 & 0.427 & 0.410 & 0.597 & 0.559 \\
    
      DDFM (ICCV'23) 
      & 0.800 & 0.915 & 0.909 & 0.827 & 0.788 & 0.870 & 0.851
      & 0.469 & 0.658 & 0.764 & 0.410 & 0.393 & 0.626 & 0.553 \\
      
      DDBF (CVPR'24) 
      & 0.754 & 0.909 & 0.926 & 0.804 & 0.753 & 0.855 & 0.834
      & 0.407 & 0.645 & 0.735 & 0.397 & 0.362 & 0.596 & 0.524 \\
      
      EMMA (CVPR'24) 
      & 0.811 & 0.916 & 0.905 & 0.815 & 0.786 & 0.876 & 0.852
      & 0.473 & 0.661 & 0.752 & 0.405 & 0.425 & \cellcolor{bestcolor}0.638 & 0.559 \\
    
      Text-IF (CVPR'24) 
      & 0.805 & 0.918 & \cellcolor{bestcolor}0.936 & 0.818 & 0.806 & 0.892 & 0.862
      & 0.478 & 0.666 & \cellcolor{bestcolor}0.782 & 0.429 & \cellcolor{bestcolor}0.448 & \cellcolor{secondcolor}0.637 & \cellcolor{secondcolor}0.574 \\
    
      FreqGAN (TCSVT'25) 
      & \cellcolor{bestcolor}0.830 & 0.911 & 0.922 & 0.807 & 0.743 & 0.872 & 0.848
      & 0.489 & 0.658 & \cellcolor{secondcolor}0.775 & 0.386 & 0.401 & 0.622 & 0.555 \\
    
      TextFusion (InfF'25) 
      & 0.764 & 0.915 & 0.930 & 0.825 & 0.785 & 0.876 & 0.849
      & 0.418 & 0.657 & 0.772 & 0.427 & 0.383 & 0.621 & 0.546 \\
    
      PromptF (JAS'25) 
      & 0.813 & 0.914 & 0.906 & 0.792 & 0.771 & \cellcolor{secondcolor}0.894 & 0.848
      & 0.473 & 0.659 & 0.773 & 0.411 & 0.417 & 0.619 & 0.559 \\
      
      \textbf{PTFuse} (Ours) 
      & \cellcolor{bestcolor}0.830 & \cellcolor{bestcolor}0.928 & \cellcolor{secondcolor}0.931 & \cellcolor{bestcolor}0.855 & \cellcolor{bestcolor}0.848 & 0.890 & \cellcolor{bestcolor}0.880
      & \cellcolor{bestcolor}0.498 & \cellcolor{bestcolor}0.677 & 0.772 & \cellcolor{bestcolor}0.438 & \cellcolor{secondcolor}0.438 & 0.619 & \cellcolor{bestcolor}0.577 \\
      \bottomrule
      \end{tabular}%
  }
\end{table*}

\begin{figure*}[htbp]
  \centering
  \includegraphics[width=\textwidth]{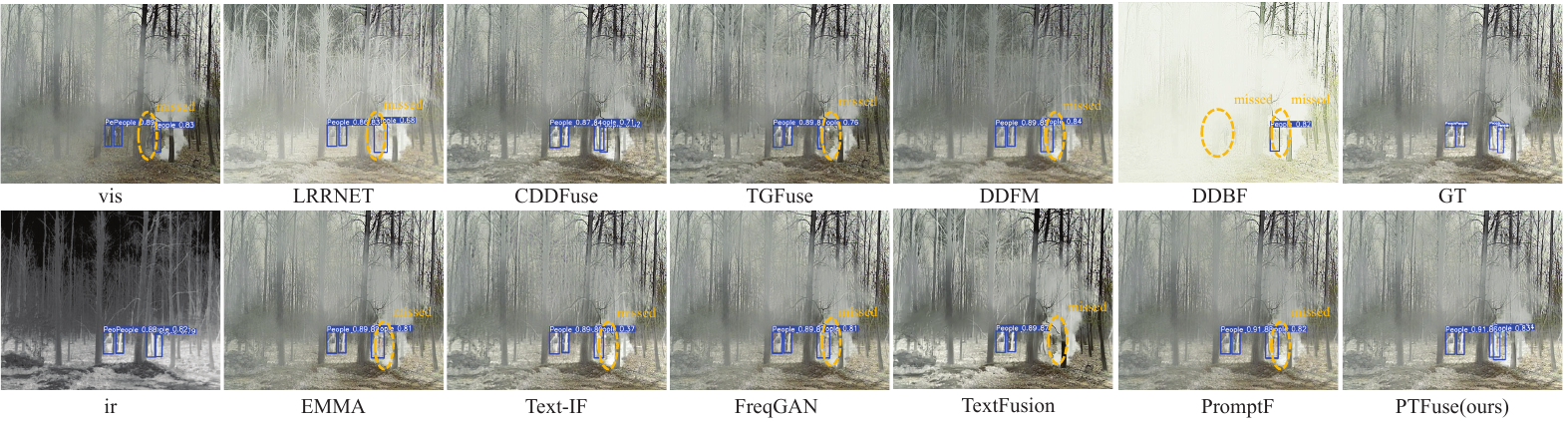}
  \caption{Detection results on Image `01438' from M$^3$FD, with visualization comparison to SOTA methods.}
  \label{fig:detect_M3FD}
\end{figure*}

\subsection{Validation on Downstream Applications}
\subsubsection{Infrared-Visible Object Detection}

\paragraph*{\textbf{\textit{Experimental Setup}}}
In addition to the fusion benchmark, the M$^3$FD dataset also provides 4,200 infrared-visible image pairs annotated for object detection. Six object categories are labeled with bounding boxes, including \textit{People, Car, Lamp, Bus, Motorcycle}, and \textit{Truck}. These images are collected under diverse conditions, such as rainy weather and smoke occlusion, to evaluate the performance of detection methods on fused results.

Following the usual protocol \cite{liu2024infrared}, the dataset is split into training, validation, and test sets in an 8:1:1 ratio. For the detection task, we adopt YOLOv5~\cite{glenn_jocher_2020_4154370} as the detector, which is a widely used model for real-time object detection. Performance is assessed using mAP@50:95 and mAP@50, which are standard evaluation metrics in object detection.

\textbf{\textit{Comparison with SOTA Methods:}} The results in Table~\ref{tab:detection_M3FD} show that our method achieves the first- or second-best performance across most categories, except for \textit{Truck} on mAP@50 and for \textit{Truck} and \textit{Bus} on mAP@50:95, thereby reaffirming the effectiveness of our approach in integrating multimodal information for object detection tasks.

Another interesting observation from Table~\ref{tab:detection_M3FD} is that, although the average mAP@50 and mAP@50:95 of all fusion methods exceed those of either single-modal image, the performance gain is not consistent across all target categories. In some cases, the infrared modality achieves superior detection performance compared with the fused images. For instance, in the \textit{People} category, our method attains an mAP@50:95 of 0.498, which is slightly higher than that of the infrared image (0.495), whereas other fusion methods fail to surpass this value. This finding is further supported by the visualization results in Fig.\ref{fig:detect_M3FD}, where our method successfully identifies the person behind the smoke with a substantially higher confidence score. These results suggest that objects with strong thermal radiation are generally difficult to benefit from image fusion in detection tasks, and inappropriate fusion strategies may even degrade performance.

We observe that mAP gains vary across categories, with the largest improvement in the \textit{Lamp} class, where mAP@50 increases from 0.798 to 0.855 relative to the best single modality. The result also surpasses two text-guided baselines, Text IF at 0.818 and PromptF at 0.792. We attribute this advantage to lamps being compact thermal radiation sources, which benefit more from infrared cues during fusion. This evidence indicates that our method is particularly effective for small, high thermal objects that are difficult to detect in complex scenes.

Overall, the mAP@50:95 of all compared methods exceeds 0.55, and mAP@50 surpasses 0.85, which are significantly higher than those of the original infrared image (0.808 for mAP@50 and 0.516 for mAP@50:95) and the original visible image (0.842 for mAP@50 and 0.539 for mAP@50:95). In terms of mAP@50, our method achieves 0.880, notably outperforming the second-best method, Text-IF, which obtains 0.862.

\subsubsection{Infrared-Visible Semantic Segmentation}

\paragraph*{\textbf{\textit{Experimental Setup}}} 

The semantic segmentation task is conducted on the FMB and MSRS datasets. Since both datasets provide official semantic masks as segmentation labels, we first generate fused images on the training and testing sets using the well-trained fusion model, and then train the semantic segmentation network on these fused images with their corresponding semantic masks.

The semantic masks in the FMB dataset include the categories: \textit{background, road, sidewalk, building, lamp, sign, vegetation, sky, person, car, truck, bus, motorcycle,} and \textit{pole}. In contrast, the MSRS dataset provides the categories: \textit{car, person, bike, curve, car\_stop, guardrail, color\_cone,} and \textit{bump,}, while the remaining pixels are considered as \textit{unlabelled}.

Following the configuration in~\cite{liu2024infrared}, we adopt SegFormer~\cite{xie2021segformer} as the segmentation model and use Intersection over Union (IoU) as the evaluation metric.

\textbf{\textit{Comparison with SOTA Methods:}} We summarize the quantitative results of the semantic segmentation task in Table~\ref{tab:segmentation_FMB_MSRS}. As shown, our method achieves the best or second-best performance across most categories on both datasets. In particular, it reaches an mIoU of 60.42 on the FMB dataset, which is substantially higher than the second-best method, Text-IF, with an mIoU of 57.83. On the MSRS dataset, our method attains an mIoU of 77.57, ranking second overall.

Among the compared methods, only Text-IF delivers performance comparable to ours, while the others show inferior results. A similar phenomenon is observed in the object detection task, where Text-IF consistently achieves competitive performance. We attribute this to the fact that both our method and Text-IF leverage text prompts to guide the fusion process, thereby enhancing the semantic content of the fused images. Such enriched semantic information benefits downstream tasks, particularly object detection and semantic segmentation, which are high-level vision tasks requiring strong semantic representation. In contrast, PromptF employs prompts in an ineffective manner, and the other methods do not utilize prompts at all, resulting in a lack of semantic guidance in the fusion process. These results suggest that semantic guidance through text prompts is critical not only for low-level tasks such as image quality assessment but also for high-level vision tasks.

\begin{figure*}[htbp]
  \centering
  \includegraphics[width=\textwidth]{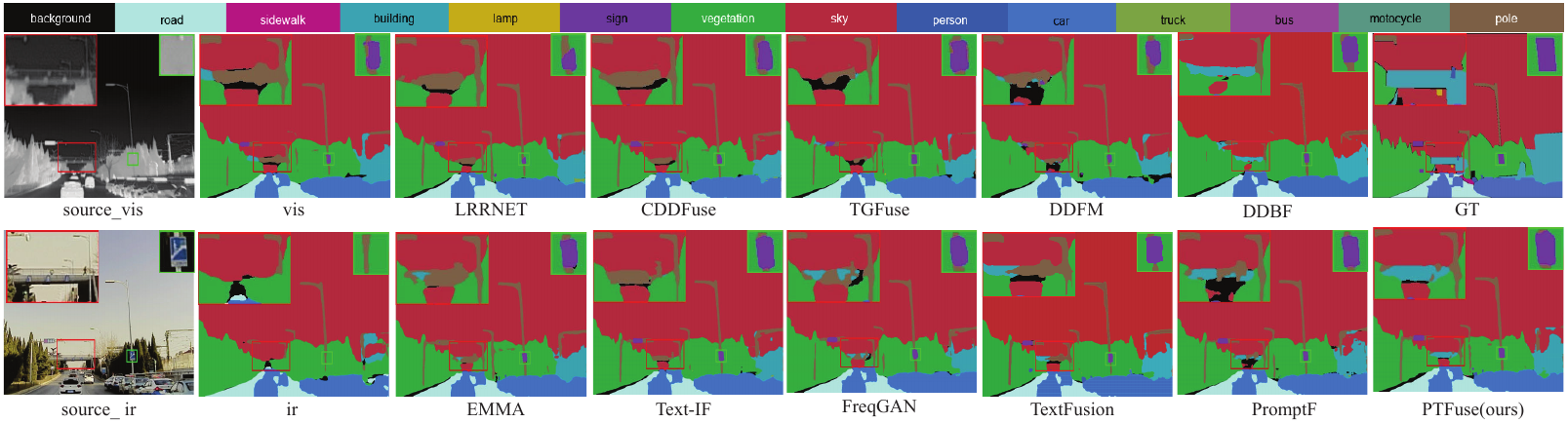}
  \caption{Segmentation results on Image `00213' from FMB, with visualization comparison to SOTA methods.}
  \label{fig:seg_FMB}
\end{figure*}

Interestingly, despite its competitive performance in the fusion benchmark, CDDFuse performs poorly in the semantic segmentation task. Specifically, on the MSRS dataset, it achieves an mIoU of 70.66, which is lower than that of the original infrared (72.21) and visible (75.77) images. This indicates that good visual quality does not necessarily align with strong semantic representation. As illustrated in Fig.\ref{fig:seg_FMB}, CDDFuse fails to correctly identify objects such as poles and buildings. We attribute this deficiency to its limitation in resolving intrinsic modal incompatibility. Without an explicit mechanism to filter out incompatible information, the fused representation becomes corrupted by incoherent feature mixtures. These ambiguous patterns confuse the segmentation network, leading to incorrect classifications and degraded performance on downstream tasks.

Another noteworthy observation is that, aside from our method, most fusion approaches fail to improve segmentation for certain categories, such as \textit{bus} on FMB and \textit{car\_stop} on MSRS. In these cases, using fused images even yields a lower IoU than using the visible image alone. For \textit{bus}, most fusion methods report IoU below 30, whereas the visible image achieves 33.19; in contrast, our method attains 59.66, more than doubling the best competing algorithm (28.15, \textit{FreqGAN}) in this category. We attribute this to the nature of street-scene segmentation, where objects frequently exhibit heavy overlap. The substantial gains further demonstrate our model's ability to handle complex downstream tasks in real scenes, particularly under occlusion and clutter.

\begin{figure*}[htbp]
  \centering
  \includegraphics[width=\textwidth]{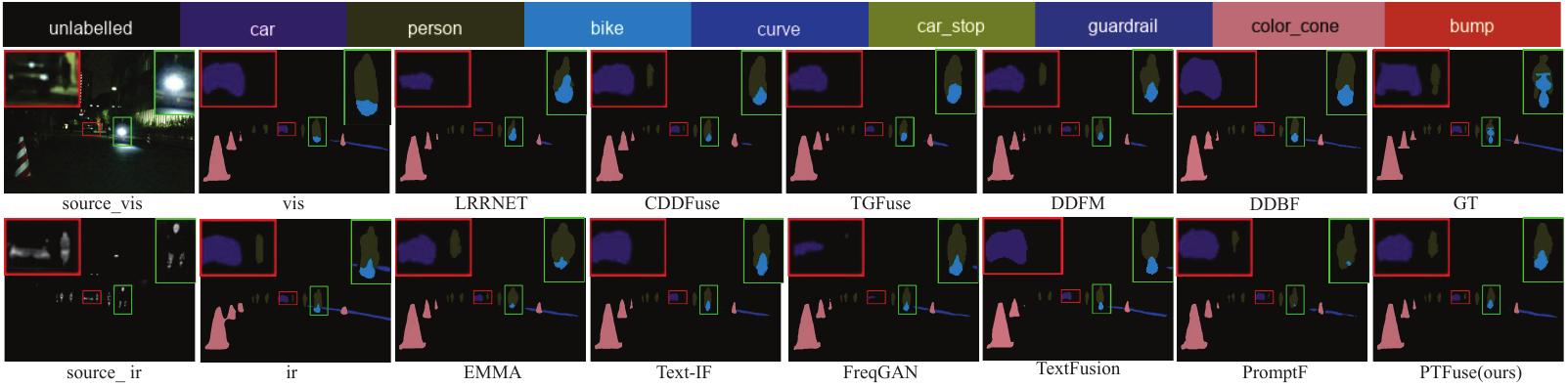}
  \caption{Segmentation results on Image `00754N' from MSRS, with visualization comparison to SOTA methods.}
  \label{fig:seg_MSRS}
\end{figure*}

We visualize the segmentation results in Fig.\ref{fig:seg_FMB} and Fig.\ref{fig:seg_MSRS} to further illustrate the performance of our method and the compared approaches on road scenes and low-light scenes, respectively. In the former case, the main challenge lies in segmenting objects with varying depth of field, while in the latter, the emphasis is on segmenting objects with low contrast. As shown, our method effectively addresses both challenging scenarios, producing clear segmentation maps with well-defined boundaries. In contrast, most competing methods yield incorrect or blurred segmentation results, failing to accurately delineate objects such as poles and buildings in road scenes or distant objects in low-light scenes.

\begin{table*}[!ht]
  \centering
  \caption{Quantitative comparison of different methods. The \colorbox{bestcolor}{best} and \colorbox{secondcolor}{second best} results are highlighted.}
  \label{tab:segmentation_FMB_MSRS}
  \resizebox{\textwidth}{!}{%
  \renewcommand{\arraystretch}{1.1}
  \setlength{\tabcolsep}{4pt}
  \begin{tabular}{lcccccccc|cccccccc}
  \toprule
  \multirow{2}{*}{\textbf{Methods}} 
  & \multicolumn{8}{c}{\textbf{FMB Dataset~\cite{liu2023segmif}}} 
  & \multicolumn{8}{c}{\textbf{MSRS Dataset~\cite{tang2022piafusion}}} \\
  \cmidrule(lr){2-9} \cmidrule(lr){10-17}
  & background & sidewalk & lamp & vegetation & person & car & bus & mIoU 
  & unlabelled & car & person & bike & curve & car\_stop & bump & mIoU \\
  \midrule
  Visible & 16.51 & 47.86 & 32.86 & 84.72 & 50.73 & 79.47 & 33.19 & 53.31 & 98.35 & 89.69 & 62.11 & 72.19 & 60.47 & 76.16 & 76.27 & 75.77 \\
  Infrared & 14.54 & 32.86 & 28.34 & 82.46 & 63.97 & 76.66 & 19.45 & 50.61 & 98.27 & 88.22 & 69.95 & 69.47 & 58.78 & 70.58 & 75.71 & 72.21 \\
  LRRNET (TPAMI'23) & 15.21 & 48.89 & 38.68 & 85.94 & 62.69 & 78.10 & 18.39 & 56.01 & 98.53 & 90.14 & 72.02 & 71.14 & 63.20 & 76.33 & 78.34 & 76.38 \\
  CDDFuse (CVPR'23) & \cellcolor{bestcolor}16.99 & \cellcolor{bestcolor}49.98 & 39.19 & 86.05 & 62.29 & 79.06 & 22.80 & 52.90 & 98.17 & 87.66 & 68.99 & 65.22 & 48.44 & 68.59 & 72.89 & 70.66 \\
  TGFuse (TIP'23) & 15.01 & 48.62 & 36.04 & 85.98 & 63.76 & 79.45 & 25.72 & 54.25 & 98.48 & 89.80 & 71.02 & 71.76 & 61.33 & 74.43 & 79.08 & 76.60 \\
  DDFM (ICCV'23) & 14.16 & 44.30 & 37.30 & 85.46 & 59.06 & 76.77 & 26.93 & 54.98 & 98.53 & 90.16 & 71.73 & 71.94 & 62.17 & 77.24 & \cellcolor{bestcolor}80.23 & 77.23 \\
  DDBF (CVPR'24) & 16.67 & 45.96 & 35.29 & 83.94 & 55.22 & 79.79 & \cellcolor{secondcolor}33.51 & 56.78 & 98.46 & 89.78 & 69.32 & 72.15 & 61.09 & 73.85 & 79.58 & 76.65 \\
  EMMA (CVPR'24) & 15.99 & 47.10 & 33.84 & 85.43 & 62.54 & 78.88 & 27.31 & 56.63 & \cellcolor{secondcolor}98.56 & \cellcolor{bestcolor}90.80 & 71.92 & \cellcolor{secondcolor}72.26 & 62.58 & \cellcolor{secondcolor}77.83 & \cellcolor{secondcolor}80.03 & \cellcolor{bestcolor}77.93 \\
  Text-IF (CVPR'24) & 16.11 & 48.44 & \cellcolor{bestcolor}39.37 & 85.98 & \cellcolor{secondcolor}64.04 & 80.49 & 19.86 & \cellcolor{secondcolor}57.83 & 98.55 & 90.07 & \cellcolor{bestcolor}72.29 & \cellcolor{bestcolor}72.31 & \cellcolor{secondcolor}63.54 & 77.76 & 79.53 & 77.48 \\
  FreqGAN (TCSVT'25) & 16.15 & 47.08 & 38.97 & \cellcolor{bestcolor}86.36 & 63.09 & 77.47 & 28.15 & 56.45 & 98.51 & \cellcolor{secondcolor}90.45 & 71.67 & 71.67 & 60.74 & 76.06 & 77.04 & 77.25 \\
  TextFusion (InfF'25) & 15.88 & 47.90 & 37.88 & 84.91 & 60.30 & \cellcolor{secondcolor}80.80 & 29.08 & 53.92 & 98.49 & 89.78 & 69.74 & 71.62 & 61.81 & 77.12 & 78.84 & 76.94 \\
  PromptF (JAS'25) & 16.29 & 49.93 & 36.11 & 85.50 & 63.94 & 79.07 & 22.41 & 56.37 & 98.52 & 90.26 & 71.48 & 71.62 & 62.10 & 77.08 & 79.84 & 77.08 \\
  \textbf{PTFuse} (Ours) & \cellcolor{secondcolor}16.68 & \cellcolor{secondcolor}49.96 & \cellcolor{secondcolor}39.34 & \cellcolor{secondcolor}86.10 & \cellcolor{bestcolor}65.74 & \cellcolor{bestcolor}82.28 & \cellcolor{bestcolor}59.66 & \cellcolor{bestcolor}60.42 & \cellcolor{bestcolor}98.57 & 90.28 & \cellcolor{secondcolor}72.22 & 71.81 & \cellcolor{bestcolor}63.64 & \cellcolor{bestcolor}78.03 & 79.00 & \cellcolor{secondcolor}77.57 \\
  \bottomrule
  \end{tabular}
  }
\end{table*}

\subsection{Ablation Studies}

\begin{figure}[!t]
  \centering
  \includegraphics[width=\columnwidth]{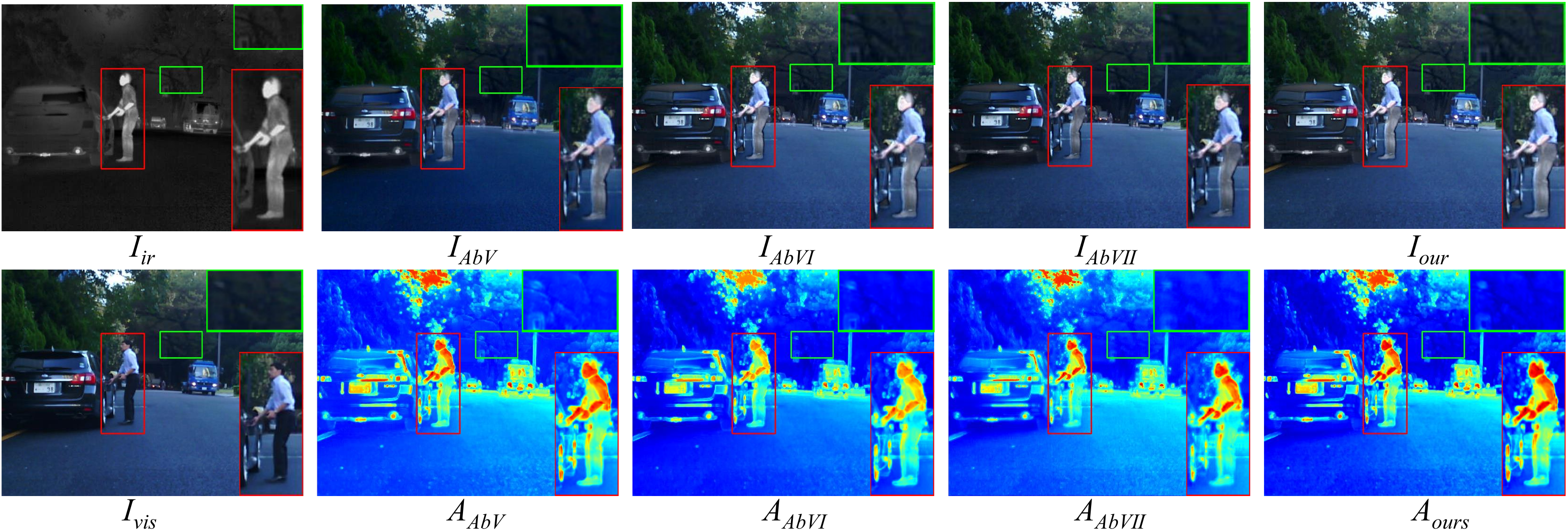}
  \caption{The ablation study on the `00209D' image in the MSRS dataset. Top row: fusion results; Bottom row: attention maps. The people in the foreground (red box) and tree trunks (green box) highlight differences in modality attribute preservation.}
  \label{fig:ablation1_1}
\end{figure}

\begin{figure}[!t]
  \centering
  \includegraphics[width=\columnwidth]{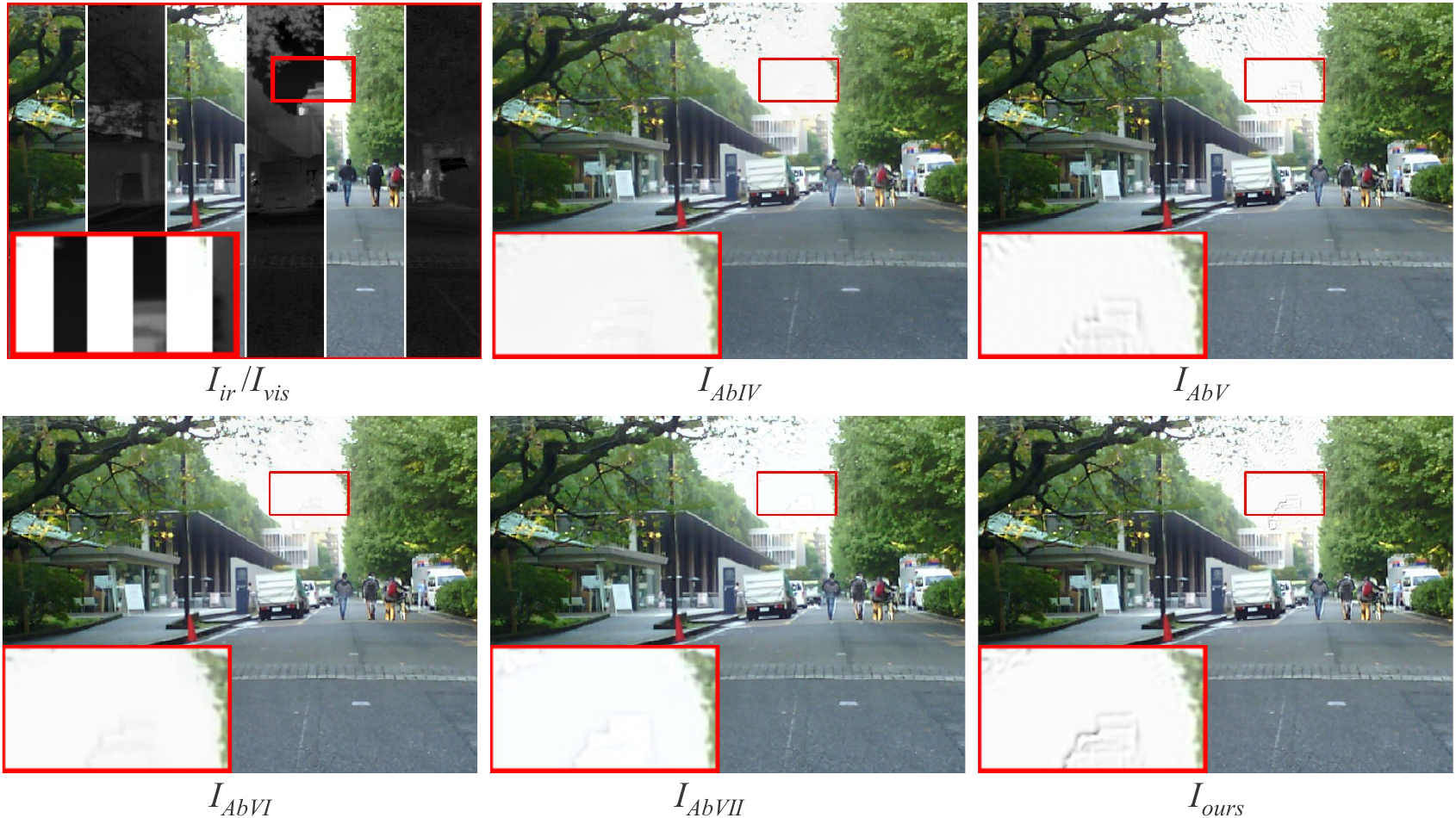}
  \caption{Visualization of the ablation study of \textit{PATS}. The highlighted region exhibits distinct modal incompatibility. By explicitly constraining the solution space to resolve these conflicts, our full model achieves superior fusion quality with preserved structural details, avoiding the degradation observed in other variants.}
  \label{fig:ablation2_1}
\end{figure}

This section reports a comprehensive ablation study to assess the effectiveness of our design in resolving modal incompatibilities. We construct several model variants and evaluate them quantitatively in Table~\ref{tab:ablation}, with qualitative comparisons shown in Fig.~\ref{fig:ablation1_1} and Fig.~\ref{fig:ablation2_1}.

\begin{table}[!t]
  \centering
  \caption{Ablation study on the proposed method. Variants I-III analyze \textit{TeMAL} (Global Semantic Specification), while IV-VII analyze \textit{PATS} (Local Incoherence Filtration). Best results are \textbf{bold}.}
  \renewcommand{\arraystretch}{1.1}
  \setlength{\tabcolsep}{4pt}
  \begin{tabular}{c ccccccc}
  \toprule
  Ablation & VIF & EN & SD & SF & AG & EI \\
  \midrule
  I (Sum)   & 1.0685 & 6.7274 & 43.7134 & 11.5918 & 3.8561 & 43.3514 \\
  II (No $T_{fus}$)  & 1.0813 & 6.7672 & 43.5012 & 11.5945 & 3.9245 & 43.7581 \\
  III (No $T_{img}$) & 1.0740 & 6.7393 & 43.4647 & 11.8038 & 3.8448 & 43.7312 \\
  \midrule
  IV (No $\mathcal{L}_{con}$) & 1.0791 & 6.7587 & 43.2963 & 11.6623 & 3.8697 & 42.9804 \\
  V (Global)  & 1.0820 & 6.7979 & 43.8675 & 11.8669 & 3.9299 & 43.6544 \\
  VI (Random) & 1.0720 & 6.7618 & 42.9084 & 11.6193 & 3.8657 & 42.8980 \\
  VII (G+R)   & 1.0846 & 6.7738 & 43.6918 & 11.5475 & 3.8321 & 42.6119 \\
  \midrule
  \textbf{Ours} & \textbf{1.0866} & \textbf{6.8006} & \textbf{44.0214} & \textbf{11.9349} & \textbf{3.9808} & \textbf{44.3087} \\
  \bottomrule
  \end{tabular}
  \label{tab:ablation}
\end{table}

\textbf{\textit{Ablation of TeMAL:}} The \textit{TeMAL} module is designed to endow the framework with explicit \textit{modality awareness}, achieved through the use of textual definitions to investigate the distinct characteristics of the fused modality.  To validate the necessity of this capability in resolving the \textit{Intrinsic Modal Incompatibility}, we design the following ablation variants:
\begin{itemize}
  \item \textbf{Ablation I}: Image and text features are directly summed. In this case, the model still incorporates modality cues from text prompts, but feature alignment is conducted in a rigid, parameter-free manner, which limits flexibility and adaptability.
  \item \textbf{Ablation II}: The fusion-level prompt $T_{\text{fus}}$ is removed from the generator. Without explicit textual guidance, the generator must rely solely on visual cues from infrared an d visible inputs, making it more challenging to achieve modality awareness during feature encoding.
  \item \textbf{Ablation III}: The modality-specific prompts $T_{\text{ir}}$ and $T_{\text{vis}}$ are removed from the discriminators. As a result, adversarial learning degenerates into enforcing only visual consistency, without explicit supervision on modality-dependent characteristics, thereby weakening modality awareness.
\end{itemize}

As shown in Table~\ref{tab:ablation} and Fig.~\ref{fig:ablation1_1}, all \textit{TeMAL} ablations underperform the full model, confirming that each component is vital for modality awareness. Ablation I delivers the weakest quality, for example VIF decreases to 1.0685, indicating that introducing prompts through hard summation is markedly less effective than our residual like soft fusion. From a qualitative perspective, removing the generator prompt (Ablation II) noticeably degrades foreground details in the red box, while removing discriminator prompts (Ablation III) compromises global information modeling in the green box. Taken together, the quantitative and qualitative evidence shows that \textit{TeMAL} is essential for robust modality awareness, jointly constraining foreground and background to achieve stronger fusion performance.

\begin{figure}[!t]
  \centering
  \includegraphics[width=\columnwidth]{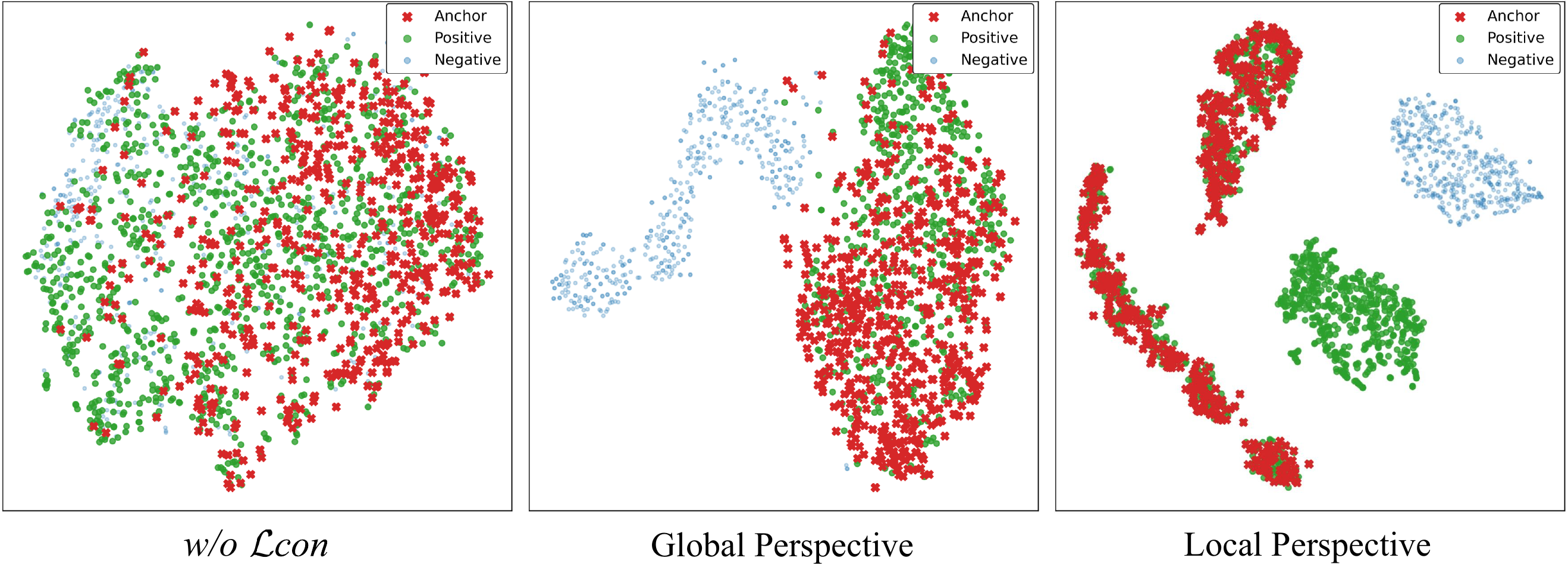}
  \caption{The t-SNE visualization of patch features. With the proposed \textit{PATS} (Right), positive samples are tightly clustered around anchors, whereas deceptive pseudo-fused patches are explicitly repelled to distant regions. This demonstrates that our strategy effectively regularizes the solution space, establishing a sharp decision boundary to distinguish robust fusion representations from ambiguous states.}
  \label{fig:ablation2_2}
\end{figure}

Building on the quantitative results, we observe that hard fusion of image and text features (Ablation V) causes the largest performance drop. To probe how the soft fusion in \textit{TeMAL} enhances modality awareness, Fig.~\ref{fig:ablation2_2} plots the trajectories of the learnable coefficients $\alpha_{\text{text}}$ and $\alpha_{\text{img}}$ in Eq.~\ref{eq:alpha_text_img} across training epochs, which quantify the dynamic weighting between textual priors and visual content. For completeness, the figure also overlays the infrared discriminator loss $\mathcal{L}_{Dis_{ir}}$, the visible discriminator loss $\mathcal{L}_{Dis_{vis}}$, and the adversarial loss $\mathcal{L}_{adv}$, as defined in Eq.~\ref{eq:dis_ir_loss}, Eq.~\ref{eq:dis_vis_loss}, and Eq.~\ref{eq:adv_loss}.

Taken together, these findings clarify how \textit{TeMAL} achieves modality aware alignment in a soft manner tailored to the distinct roles of the generator and each discriminator, thereby validating our design.

\begin{figure}[!t]
  \centering
  \includegraphics[width=\columnwidth]{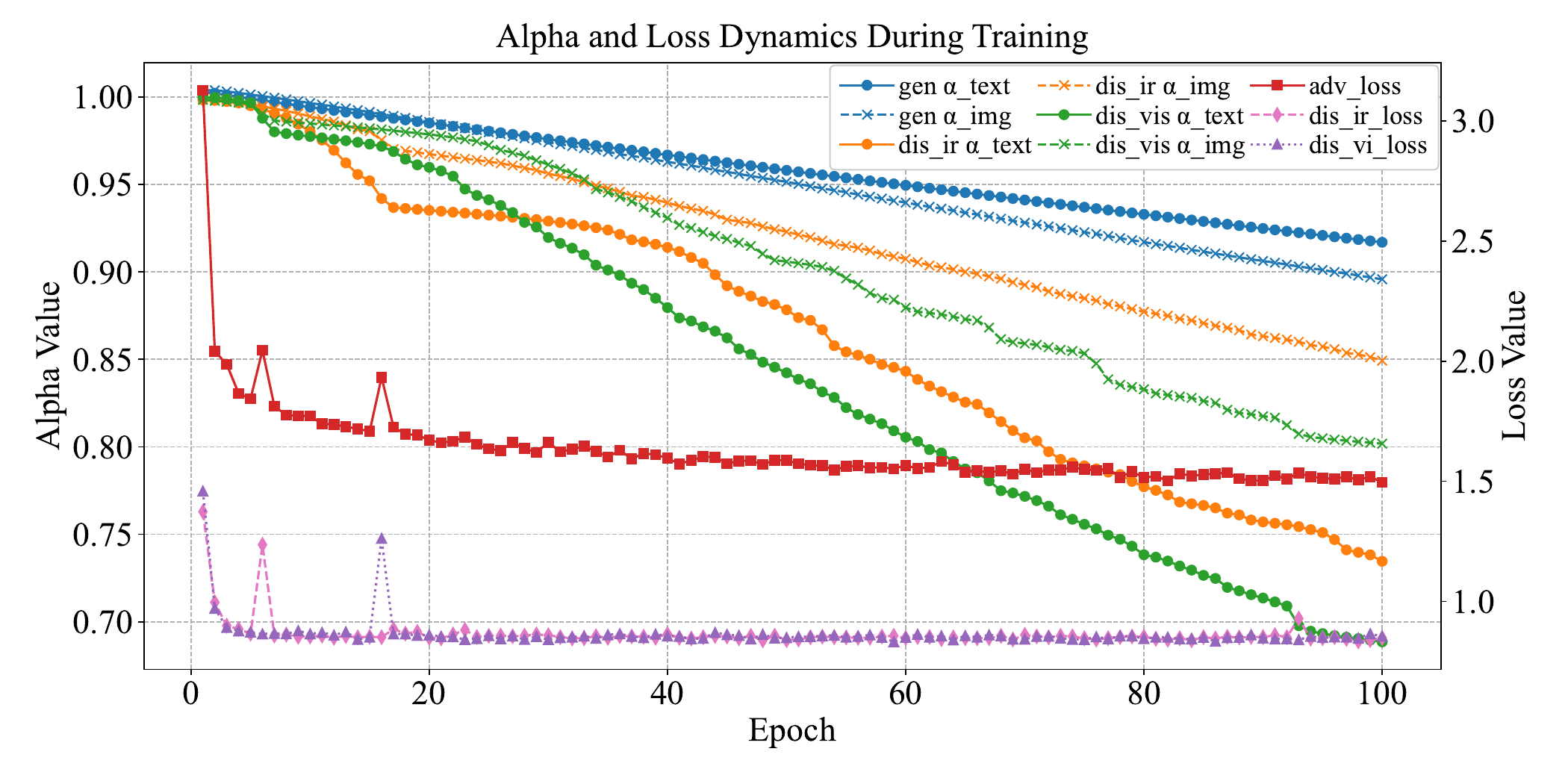}
  \caption{Training Dynamics of Learnable Parameters $\alpha_{\text{text}}$, $\alpha_{\text{img}}$ (in $ G(\cdot) $, $\module{Dis}_{\text{ir}}(\cdot)$ and $\module{Dis}_{\text{vis}}(\cdot)$) and Losses $\mathcal{L}_{adv}$, $\mathcal{L}_{Dis_{ir}}$, $\mathcal{L}_{Dis_{vis}}$}
  \label{fig:ablation1_2}
\end{figure}

\textbf{\textit{Ablation of PATS:}} The \textit{PATS} module is introduced to prevent the fused results from falling into wrong `third-party' patterns. To verify its efficacy, we examine the following variants:
\begin{itemize}
    \item \textbf{Ablation IV:} The triplet loss is removed. Without this design, the fused result is likely to conform to an incorrect `third-party' pattern.
    \item \textbf{Ablation V:} Self-supervision is conducted on a global scale rather than on localized patches. This alternative would generate image-level pseudo-fused samples rather than patch-level ones, so as to disregard local discrepancies. Furthermore, the anchors and positives are derived from the complete image, indicating that the resemblance in the `third-party' modality is imposed on the full image. 
    \item \textbf{Ablation VI:} Triplets are constructed via random sampling, discarding the specific metrics for anchors, positives, and negatives. This arbitrary selection does not focus on high-information regions or difficult constraints, leading to ambiguous self-supervision that may not effectively refine the solution spaces.
    \item \textbf{Ablation VII:} Combining Ablation V and VI, this variant lacks both local focus and targeted sampling, providing the weakest supervision that is insufficient to effectively regularize the solution space.
\end{itemize}
As shown in Table~\ref{tab:ablation} and Figure~\ref{fig:ablation2_1}, the consistent performance drops across all variants confirm that each design element within \textit{PATS} is critical for mitigating wrong `third-party' patterns. For illustration, we emphasize Ablation IV (removing $\mathcal{L}_{\text{con}}$) as a primary example, which suffers a significant decline in informational richness (e.g., SF: $11.93 \rightarrow 11.66$). More importantly, the visualization results presented in Figure~\ref{fig:ablation2_1} demonstrate that, in the absence of \textit{PATS}, the fused result tends to overly resemble the visible modality, exhibiting overexposure in the distant building structure. In contrast, our model maintains a `third-party' pattern that preserves both the overall illumination of the sky and the details of the building, which can not be captured from either modality.

To verify whether the patch-level features $\mathit{f}^{t}$ extracted in Eq.~\ref{eq:feature_extract} effectively encode the boundaries of the solution space, we visualize their latent distribution using t-SNE analysis. This analysis aims to determine if the learned representations possess the discriminative capability to distinguish desired `third-party' from deceptive ones in modality. We compare the feature manifolds in Fig.~\ref{fig:ablation2_2} under three experimental settings: without $\mathcal{L}_{\text{con}}$ (Ablation I), \textit{PATS} applied at the global level (Ablation II), and our full local-wise \textit{PATS} strategy.

As shown in Fig.~\ref{fig:ablation2_2}, removing $\mathcal{L}_{\text{con}}$ (Ablation IV) yields no separation among sample types, demonstrating the model's inability to discern the `third-party' modality from deceptive pseudo-fused samples. Furthermore, compared with our model, the global setting (Ablation V) still produces mixed regions in the visualization, where negatives are clustered near anchors. This implies that global-level self-supervision is inadequate to promote the model for pursuing an ideal `third-party' modality. Conversely, the patch-wise setting in \textit{PATS} achieves a clean margin, effectively repelling the deceptive pseudo-fused patches. 

\section{Discussion}

This section provides the discussion of several key components in our method, all the experiments are conducted on the MSRS dataset. Except for the discussed configurations, other settings remain consistent with those in Section~\ref{sec:main_experiment}.

\subsection{Discussion on Prompt Style}

\begin{table}[!ht]
  \centering
  \caption{Discussion on text content. Best results in \textbf{bold}.}
  \renewcommand{\arraystretch}{1.1}
  \resizebox{\columnwidth}{!}{%
  \begin{tabular}{lcccccc}
  \toprule
  Text Content & VIF & EN & SD & SF & AG & EI \\
  \midrule
  Modality info only & 1.0652 & 6.7053 & 43.6195 & 11.6472 & 3.7991 & 42.2443 \\
  Description only & 1.0708 & 6.7209 & 43.5569 & 11.8115 & 3.9248 & 43.7364 \\
  Full prompt  & \textbf{1.0866} & \textbf{6.8006} & \textbf{44.0214} & \textbf{11.9349} & \textbf{3.9808} & \textbf{44.3087} \\
  \bottomrule
  \end{tabular}%
  }
  \label{tab:prompt_discussion}
\end{table}

\subsubsection{Prompt Template} 

Our text prompts follow a unified template encoding modality information ($\mathcal{M}$) and a fine-grained, modality-specific description ($\mathcal{D}$). To examine how prompt content influences fusion performance, we consider two simplified templates:
\begin{itemize}
  \item Modality information only: A/An $\mathcal{M}$ image.
  \item Description only: A/An image, which $\mathcal{D}$.
\end{itemize}
Here $\mathcal{M}$ specifies the modality, for example infrared or visible, and $\mathcal{D}$ specifies fine grained attributes, for example strong thermal saliency or sharp textures.

Table~\ref{tab:prompt_discussion} reveals an interesting hierarchy: while the combined prompt yields the best performance, the fine-grained description ($\mathcal{D}$) proves more critical than the modality name ($\mathcal{M}$) alone. Specifically, using only the modality name provides a basic identity but lacks an accurate description of the properties that the fused modality should possess. Without these specific attribute constraints, the model fails to capture necessary texture and contrast details. Conversely, relying solely on descriptions improves structural metrics by providing direct visual cues, but misses the explicit \textit{modality awareness}. By integrating the identity ($\mathcal{M}$) with its specific properties ($\mathcal{D}$), the full prompt provides a complete `third-party' definition. This ensures the fused image is not only structurally rich but also semantically consistent.

\subsubsection{Prompt Complexity}
\label{sec:prompt_complexity}

\begin{figure}[htbp]
  \centering
  \includegraphics[width=\columnwidth]{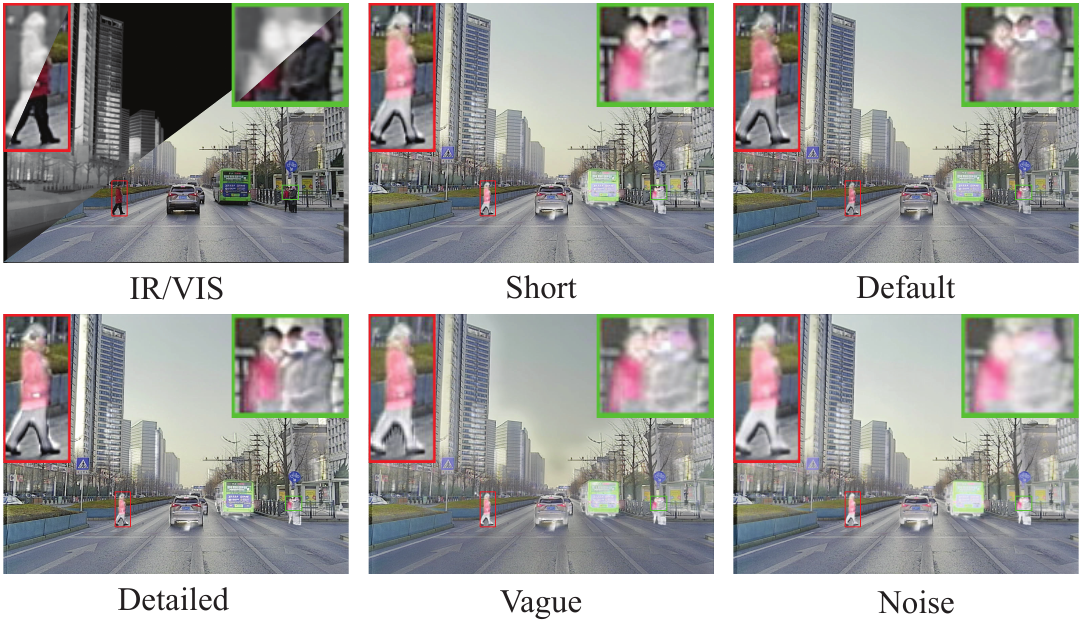}
  \caption{Visual comparison of fusion results under various prompt conditions.}
  \label{fig:prompt_analize}
\end{figure}

In addition to simplifying the prompt content through the removal of modality, we have also assessed our model by altering the complexity of the prompt description. Five distinct styles of prompts can be identified: Short, Default, Detailed, Vague, and Noisy, which are as follows:

\begin{itemize}
    \item \textbf{Default:} The original prompts mentioned in Section~\ref{setup}, which serves as the baseline for comparison.
    \item \textbf{Short:} A minimal prompt (``A fused image.''), which absents the fine-grained modality guidance.
    \item \textbf{Detailed:} A content-specific prompt tailored to the local instances within the scene (``A fused infrared-visible image specifically guided to accentuate the thermal silhouettes of pedestrians while maintaining the fine-grained structural definition of the surrounding environment.''). This prompt offers instance-level semantic instructions in addition to the modality-level counterparts.
    \item \textbf{Vague:} A generic prompt (``A good picture.''). The modality descriptions are completely missing in this prompt.
    \item \textbf{Noisy:} An entirely confusing prompt (``A colorful painting of a cat playing in the park.''). This prompt is presented in a heuristic manner.
\end{itemize}
The visual results of fusion under varying prompt conditions are illustrated in Figure~\ref{fig:prompt_analize}. The results indicate an obvious degradation in performance for Short, Vague, and Noisy prompts when compared to the Default prompt. This can be attributed to the inadequate quality of the first prompt style in delivering precise descriptions of modality, while the other two styles are not relevant to the fusion task related to modality identity. The detailed prompt, which offers more specific instructions, yields a comparable fused result to the default prompt. Nonetheless, the comprehensive prompt necessitates the additional incorporation of instance-level semantic description, a task that proves challenging to realize in practical IoT contexts. Consequently, we consider the default prompt to be the optimal balance between performance and practical implementation.

\subsection{Discussion on Modality Bias}

We examine the weighting ratio $(\lambda_{\text{ir}}:\lambda_{\text{vis}})$ in the generator's adversarial loss (Eq.~\ref{eq:adv_loss}). These hyperparameters control the balance between features extracted by $\module{Dis}_{\text{ir}}$ and $\module{Dis}_{\text{vis}}$ with respect to the textual semantics $f_{\text{text}}^{\text{fus}}$. When the ratio exceeds 1, the infrared branch receives a stronger text conditioned adversarial signal; when it is below 1, the visible branch is emphasized.

\begin{table}[htbp]
  \centering
  \caption{Discussion on modality bias. Best results are highlighted in \textbf{bold}.}
  \renewcommand{\arraystretch}{1.1}
  \resizebox{\columnwidth}{!}{%
  \begin{tabular}{lcccccc}
  \toprule
  Setting & VIF & EN & SD & SF & AG & EI \\
  \midrule
  $\lambda_{ir}$:$\lambda_{vis}$=10:1 & 1.0831 & 6.7674 & 43.6326 & 11.5960 & 3.8539 & 43.8138 \\
  $\lambda_{ir}$:$\lambda_{vis}$=1:10 & 1.0760 & 6.7528 & 43.1980 & 11.5969 & 3.8490 & 43.7610 \\
  $\lambda_{ir}$:$\lambda_{vis}$=1:1 (ours) & \textbf{1.0866} & \textbf{6.8006} & \textbf{44.0214} & \textbf{11.9349} & \textbf{3.9808} & \textbf{44.3087} \\
  \bottomrule
  \end{tabular}%
  }
  \label{tab:modality_bias_discussion}
\end{table}

As shown in Table~\ref{tab:modality_bias_discussion}, the balanced setting $1:1$ yields the best performance, validating that the `third-party' modality is best constructed through an equilibrium of complementary features. However, a notable asymmetry is observed: biasing towards infrared ($10:1$) consistently outperforms biasing towards visible ($1:10$). This suggests that while a balanced trade-off is optimal, the intrinsic characteristics of the fused modality derive more substantially from infrared intensity distributions than from visible textures. In other words, the core identity of the fused image, particularly its target saliency, relies more heavily on thermal cues. This finding aligns with the consensus that infrared information often serves as the fundamental basis for fusion tasks~\cite{yang2023infrared, bai2024ibfusion}.

\subsection{Discussion on Hard Triplet Selection Hyperparameters $K_{\text{neg}}$, $K_{\text{pos}}$ and $n$}

\begin{table}[!ht]
  \centering
  \caption{Discussion on Triplets Selection Hyperparameters. The best results are highlighted in \textbf{bold}.}
  \renewcommand{\arraystretch}{1.1}
  \setlength{\tabcolsep}{3.5pt}
  \resizebox{\columnwidth}{!}{%
  \begin{tabular}{lcccccc}
  \toprule
  sample ratio and patch size & VIF & EN & SD & SF & AG & EI \\
  \midrule
  $ K_{\text{pos}} = 2 $, $ K_{\text{neg}} = 4 $, n=16 & 1.0773 & 6.7128 & 43.1693 & 11.6702 & 3.8858 & 42.4084 \\
  $ K_{\text{pos}} = 2 $, $ K_{\text{neg}} = 8 $, n=16 & 1.0860 & 6.7846 & \textbf{44.0736} & 11.8762 & \textbf{3.9899} & 43.9496 \\
  $ K_{\text{pos}} = 2 $, $ K_{\text{neg}} = 16 $, n=16 & 1.0809 & 6.7997 & 43.6790 & 11.8975 & 3.9115 & 43.4594 \\
  $ K_{\text{pos}} = 2 $, $ K_{\text{neg}} = 4 $, n=32 & 1.0799 & 6.7573 & 43.4598 & 11.7189 & 3.8886 & 43.1925 \\
  $ K_{\text{pos}} = 2 $, $ K_{\text{neg}} = 16 $, n=32 & 1.0721 & 6.7210 & 43.4712 & 11.6805 & 3.8876 & 43.3171 \\
  $ K_{\text{pos}} = 1 $, $ K_{\text{neg}} = 8 $, n=32 & 1.0801 & 6.7410 & 43.7229 & 11.8859 & 3.9810 & 43.3776 \\
  $ K_{\text{pos}} = 4 $, $ K_{\text{neg}} = 8 $, n=32 & 1.0812 & 6.7902 & 43.6305 & 11.7080 & 3.9034 & 43.3386 \\
  $ K_{\text{pos}} = 8 $, $ K_{\text{neg}} = 8 $, n=32 & 1.0696 & 6.7316 & 43.0556 & 11.7647 & 3.8701 & 43.3704 \\
  $ K_{\text{pos}} = 2 $, $ K_{\text{neg}} = 8 $, n=32(Ours)  & \textbf{1.0866} & \textbf{6.8006} & 44.0214 & \textbf{11.9349} & 3.9808 & \textbf{44.3087} \\
  \bottomrule
  \end{tabular}%
  }
  \label{tab:pos_neg_patch_discussion}
\end{table}

The performance of \textit{PATS} involves three hyperparameters: the patch size $n$, and the number of positive ($K_{\text{pos}}$) and negative ($K_{\text{neg}}$) samples. $n$ specifies the spatial size of the patches used for local feature extraction. $K_{\text{pos}}$ reinforces the alignment with high-information source features, ensuring the fused representation remains anchored to valid physical traits, while $K_{\text{neg}}$ controls the diversity of the spatially misaligned states that the model is trained to repel.

Table~\ref{tab:pos_neg_patch_discussion} indicates that performance varies with these configurations. Regarding the patch size, $n=32$ generally yields better results than $n=16$. We attribute this to the limited receptive field of smaller patches, which may fail to capture sufficient distinctive traits to define the local modality identity. In contrast, a moderate size ($n=32$) provides adequate context to recognize and reject misaligned patterns caused by modal incompatibility.

For sample selection, setting $K_{\text{pos}}=2$ with $K_{\text{neg}}=8$ yields the best results. A moderate number of positives ($K_{\text{pos}}=2$) provides focused guidance, anchoring the fused representation to the most distinct source traits. Increasing positives (e.g., $K_{\text{pos}}=8$) degrades performance, likely because it forces the model to accommodate potentially redundant or conflicting source features, thereby diluting the unique identity of the fused modality. On the negative side, $K_{\text{neg}}=8$ offers an optimal balance. Too few negatives ($K_{\text{neg}}=4$) fail to cover the diversity of spatially misaligned patches, resulting in insufficient constraints on the solution space. Conversely, setting $K_{\text{neg}}=16$ relaxes the hardness threshold, inevitably including a large proportion of easy negatives that exhibit obvious mismatches and lack training difficulty. Treating these trivial samples equally with hard negatives dilutes the optimization focus. Consequently, the model is not sufficiently forced to distinguish subtle modal conflicts, resulting in a loose decision boundary that fails to rigorously refine the fusion identity.
\subsection{Discussion on Temperature Parameter $\tau$}

\begin{table}[!ht]
  \centering
  \caption{Ablation study on temperature parameter $\tau$. Best results in \textbf{bold}.}
  \renewcommand{\arraystretch}{1.1}
  \resizebox{\columnwidth}{!}{%
  \begin{tabular}{lcccccc}
  \toprule
  Configuration & VIF & EN & SD & SF & AG & EI \\
  \midrule
  $\tau = 0.001$ & 1.0689 & 6.7254 & 43.3040 & 11.6122 & 3.8466 & 42.7276 \\
  $\tau = 0.01$  & 1.0656 & 6.7487 & 43.7415 & 11.5702 & 3.9634 & 42.9010 \\
  $\tau = 0.1$ (Ours) & \textbf{1.0866} & \textbf{6.8006} & \textbf{44.0214} & \textbf{11.9349} & \textbf{3.9808} & \textbf{44.3087} \\
  $\tau = 1$     & 1.0779 & 6.7321 & 43.0944 & 11.5562 & 3.9086 & 43.3290 \\
  $\tau = 10$    & 1.0712 & 6.7213 & 42.8028 & 11.5129 & 3.8015 & 42.2403 \\
  $\tau = 100$   & 1.0522 & 6.7269 & 42.9608 & 11.4818 & 3.7763 & 41.9647 \\
  \bottomrule
  \end{tabular}%
  }
  \label{tab:tau_ablation}
\end{table}

The $\tau$ parameter in Equation~\ref{eq:cosine_sim} serves a fundamental function in self-supervised learning, as it regulates the difficulty of the contrastive distribution. A smaller $\tau$ would increase the values of $S_{\text{pos}}$ and $S_{\text{neg}}$, thereby making $\mathcal{L}_{\text{con}}$ more dominant in the optimization process, and vice versa. In order to assess the sensitivity of our framework to this parameter, we performed an ablation study by varying $\tau$ within the range of 0.001 to 100. The data presented in Tab.~\ref{tab:tau_ablation} indicates that the model obtained optimal performance at $\tau = 0.1$.

Neither an increased $\tau$ nor a decreased $\tau$ can yield superior results compared to the default configuration. The experimental findings indicate a specific trend in which an excessively large $\tau$ results in considerable performance decline, as evidenced by the VIF decreasing to 1.0522 at $\tau=100$. In this scenario, the inadequate penalization of the wrong pattern in the `third-party' modality results in a notable deterioration of fusion quality. The results demonstrate the necessity of maintaining a moderate temperature to suppress potential failure cases, thereby aiding the model in enhancing the overall quality of the fused image.

\subsection{Discussion on Computational Complexity}
\label{sec:efficiency}

We have conducted a comprehensive computational complexity analysis to evaluate the feasibility of deploying the proposed PTFuse in real-world IoT scenarios. To align the evaluation with practical application requirements, all inference measurements are conducted using $640 \times 480$ input image pairs, which is the native resolution of the MSRS dataset.

As presented in Tab.~\ref{tab:efficiency}, PTFuse maintains a highly lightweight parameter footprint of only $1.31$\,M, significantly reducing the memory burden compared to other text-guided fusion methods like Text-IF ($136.25$\,M) and PromptF ($7.44$\,M). This efficiency is achieved because the auxiliary textual branches and discriminators introduced for prompt-guided adversarial learning are completely discarded during inference, keeping the actual deployment cost strictly bounded. In terms of computational latency, while its FLOPs and execution time are higher than GAN-based method such as DDBF, PTFuse exhibits a clear efficiency advantage over existing prompt-driven frameworks, running approximately 2.5 times faster than both PromptF and Text-IF.

In terms of training costs, PTFuse only requires 7922.13 megabytes of GPU memory and completes the training process within $12.6$\,hours. In contrast, recent multimodal or text-guided architectures have significant computational bottlenecks during training; for instance, EMMA requires nearly $18.7$\,GB of GPU memory and $36.6$\,hours, while the prompt-driven PromptF requires more than $18.2$\,GB of GPU memory and up to $93.2$\,hours. In contrast, our architecture successfully reduces hardware requirements and accelerates convergence speed.

\begin{table}[!ht]
  \centering
  \renewcommand{\arraystretch}{1.2}
  \setlength{\tabcolsep}{6pt}
  \caption{Computational Complexity Analysis of Different Methods. ``---'' indicates that DDFM is a training-free method.}
  \label{tab:efficiency}
  \resizebox{\columnwidth}{!}{%
  \begin{tabular}{l cccccc}
  \toprule
  \textbf{Methods} & \textbf{FLOPs (G)} & \textbf{Params (M)} & \textbf{FPS} & \textbf{Time (ms)} & \textbf{Max VRAM (MB)} & \textbf{Train Time (h)} \\
  \midrule
  LRRNET (TPAMI'23)     & 14.17   & 0.05   & 10.41 & 96.03  & 8562.20  & 9.1  \\
  CDDFuse (CVPR'23)    & 547.74  & 1.19   & 4.53  & 220.95 & 21200.20 & 6.1  \\
  TGFuse (TIP'23)      & 95.56   & 137.34 & 34.92 & 28.64  & 9603.66  & 28.9 \\
  DDFM (ICCV'23)       & 5220.52 & 552.81 & 1.43  & 699.77 & ---      & ---  \\
  DDBF (CVPR'24)       & 16.95   & 0.03   & 73.07 & 13.69  & 3251.20  & 6.4  \\
  EMMA (CVPR'24)       & 41.54   & 1.52   & 24.97 & 40.05  & 18732.82 & 36.6 \\
  Text-IF (CVPR'24)    & 2255.33 & 136.25 & 2.79  & 358.88 & 8472.82  & 11.2 \\
  FreqGAN (TCSVT'25)   & 25.94   & 1.83   & 54.20 & 18.45  & 1096.42  & 2.1  \\
  TextFusion (InfF'25) & 20.70   & 0.07   & 15.20 & 65.80  & 6316.89  & 2.35 \\
  PromptF (JAS'25)     & 530.53  & 7.44   & 2.88  & 347.28 & 18298.88 & 93.2 \\
  \rowcolor{gray!15} \textbf{PTFuse} (Ours) & 174.48 & 1.31 & 7.17 & 139.38 & 7922.13 & 12.6 \\
  \bottomrule
  \end{tabular}%
  }
\end{table}

\section{CONCLUSION AND LIMITATIONS}

In this paper, we revisited the conventional assumption of harmonious synthesis in infrared-visible image fusion and identified its failure to address \textit{Intrinsic Modal Incompatibility}.

To overcome this limitation, we proposed \textit{PTFuse}, a framework that establishes a clear identity for the `third-party' modality. Specifically, we introduced \textit{Text-Guided Modality-aware Adversarial Learning (TeMAL)} to shift the paradigm from content awareness to modality awareness, utilizing text prompts to anchor the global semantic attributes. Complementing this, we designed \textit{Patch-Aware Triplet Supervision (PATS)} to prevent the fused results from the wrong `third-party' modality, thereby effectively refining the solution space by enforcing strict local structural fidelity. 

Extensive experiments demonstrate that \textit{PTFuse} not only achieves state-of-the-art performance in visual quality but also delivers significant gains in downstream detection and segmentation. In future works, we will shift our focus from the well-registered image fusion to the more challenging joint registration-fusion problem, aiming to resolve misalignment issues in real-world IoT applications. 
\bibliographystyle{IEEEtran}
\bibliography{reference}

\end{document}